\documentclass[11pt]{elsarticle} 

\usepackage[utf8]{inputenc}
\usepackage[T1]{fontenc}
\usepackage{amsmath}
\usepackage{subcaption}
\usepackage{amssymb}
\usepackage{amsfonts}
\usepackage{amsthm}
\usepackage{booktabs}
\usepackage{array}
\usepackage{makecell}
\usepackage{graphicx}
\usepackage{lineno}
\usepackage{multirow}
\usepackage{hyperref}
\usepackage{xcolor}
\usepackage[ruled,vlined]{algorithm2e}
\SetKwInOut{KwRequire}{Require}
\SetKwInOut{KwEnsure}{Ensure}
\SetKwComment{Comment}{$\triangleright$\ }{}
\newcommand{\graycomment}[1]{\Comment{\textcolor{gray}{#1}}}
\DontPrintSemicolon
\SetAlFnt{\small}
\SetAlCapFnt{\small}
\usepackage{float}
\usepackage{placeins}

\newcommand{\figslot}[4]{%
  \IfFileExists{#1}{\includegraphics[width=#2]{#1}}{%
    \fbox{\parbox[c][#3][c]{\dimexpr#2-2\fboxsep-2\fboxrule\relax}{\centering\small
      \textcolor{red}{\textbf{[Placeholder]}}\\[2pt]\texttt{\detokenize{#1}}\\[2pt]#4}}}}

\usepackage[nolist]{acronym}
\begin{acronym}
\acro{PDE}[PDE]{partial differential equations}
\acro{DG}{discontinuous Galerkin}
\acro{BC}{boundary condition}
\acro{KANs}{Kolmogorov-Arnold networks}
\acro{KAN}{Kolmogorov-Arnold network}
\acro{SciML}{Scientific machine learning}
\acro{BCs}{\ac{BC}s}
\acro{MLPs}{multilayer perceptrons}
\acro{ML}{machine learning}
\acro{RBFs}{radial basis functions}
\acro{PINNs}{physics-informed neural networks}
\acro{DeepONet}{deep operator networks}
\acro{EDNNs}{evolutionary deep neural networks}
\acro{EvoKAN}{evolutionary \ac{KAN}}
\acro{GP}{Gaussian process}
\acro{SAV}{scalar auxiliary variable}
\acro{EDNN}{evolutionary deep neural networks}
\acro{PINN}{physics-informed neural networks}
\acro{RTE}{radiative transfer equation}
\acro{MC}{Monte Carlo}
\end{acronym}

\usepackage[
left=3.8cm,
right=3.8cm,
top=4.8cm,
bottom=4.8cm
]{geometry}

\newcommand{\R}{\mathbb{R}}
\newcommand{\uu}{\mathbf{u}}
\newcommand{\nn}{\mathbf{n}}

\newcommand{\Gmat}{\mathcal{G}}

\theoremstyle{plain}
\newtheorem{theorem}{Theorem}[section]
\newtheorem{proposition}[theorem]{Proposition}
\newtheorem{corollary}[theorem]{Corollary}

\theoremstyle{definition}

\theoremstyle{remark}
\newtheorem{remark}[theorem]{Remark}

\begin{document}

\begin{frontmatter}


\title{Machine Learning Moment Closure for the Radiative Transfer Equation: Enforcing Hyperbolicity and Wave-Speed Bounds}

\author[1]{Bongseok Kim}
\author[1,2]{Guang Lin\corref{cor1}}

\cortext[cor1]{Corresponding author.}
\ead{guanglin@purdue.edu}

\address[1]{School of Mechanical Engineering, Purdue University, West Lafayette, IN, USA}
\address[2]{Department of Mathematics, Purdue University, West Lafayette, IN, USA}


\begin{abstract}
The accuracy of moment methods for radiative transfer depends on the closure of the radiation pressure tensor. Neural closures can be more accurate than analytical ones. However, neural closures may lose hyperbolicity or produce characteristic speeds that exceed the speed of light. We propose a hyperbolic neural (HN) closure for moment systems that, by construction, guarantees hyperbolicity and bounds the magnitude of every characteristic speed by the speed of light for every fixed value of the gradient features. The network predicts the coefficient matrices of the quasilinear moment system through a common symmetric positive definite symmetrizer. Every directional matrix is therefore diagonalizable with real eigenvalues. We show that the speed-of-light bound in every direction is equivalent to a family of matrix inequalities indexed by the direction. In two spatial dimensions, the matrix Fej\'er--Riesz theorem reduces this family to a single linear matrix inequality. A closed-form constraint layer maps every network output into the admissible set. The resulting matrices are used directly in a partially conservative discontinuous Galerkin scheme. We demonstrate the closure on the two-dimensional $M_1$ system for lattice, two-source, and crooked-pipe benchmarks. The characteristic speeds stay below the speed of light at every recorded iteration. A single HN closure predicts the steady energy density more accurately than the Levermore and Minerbo closures in all fifteen material settings, including twelve not used for training.
\end{abstract}

\begin{keyword}
Scientific machine learning \sep Radiative transfer equation \sep Moment closure \sep Hyperbolicity \sep Characteristic speed \sep Structure-preserving machine learning
\end{keyword}

\end{frontmatter}


\clearpage
\section{Introduction}
Radiative transfer arises in diverse physical phenomena, including astrophysics \cite{gonzalez2007heracles}, plasma physics \cite{fleck1971implicit}, atmospheric science \cite{cahalan2005i3rc}, biomedical optics \cite{klose2002optical_forward}, and heat transfer \cite{chai1994finite}. The \ac{RTE} is a kinetic equation whose solution depends on space, angle, frequency, and time. Its direct numerical simulation is therefore expensive. Moment methods~\cite{levermore1996moment} reduce this cost by replacing the angular dependence with a finite hierarchy of moment equations. The $M_1$ method~\cite{murchikova2017analytic,levermore1984relating} truncates the hierarchy at second order and evolves the radiation energy density and the radiation flux. The resulting system is not closed. The equation for the flux contains the radiation pressure tensor, which must be expressed in terms of the evolved moments. This is the \textit{closure problem}.

Analytical closures, such as the Levermore closure~\cite{levermore1984relating}, the Minerbo closure~\cite{minerbo1978maximum}, and the related formulations surveyed in~\cite{murchikova2017analytic}, express the pressure tensor through a scalar Eddington factor of the flux factor. They are robust. Their restrictive form, however, limits their accuracy in strongly anisotropic regimes and for complex angular distributions~\cite{frank2007radiative,hauck2011entropy}. Machine learning (ML)\acused{ML} closures offer more flexibility. A learned closure, however, directly determines the flux Jacobian, or the coefficient matrix in gradient formulations, and thereby the propagation of waves. The resulting system must therefore remain \textit{hyperbolic}. Hyperbolicity requires real eigenvalues and a complete set of eigenvectors of the coefficient matrix in every direction~\cite{dafermos2005hyperbolic,godlewski2013numerical}. For radiation, the characteristic speeds must in addition not exceed the speed of light. Both requirements are essential for the numerical methods used for transport problems, such as \ac{DG} methods~\cite{reed1973triangular,cockburn1989tvb,cockburn1990tvb,cockburn1998runge}, weighted essentially non-oscillatory schemes~\cite{balsara2020weno}, and approximate Riemann solvers~\cite{balsara2018hlli,balsara2025multidimensional}. The numerical dissipation and stability of these methods rely on the characteristic structure.

Several \ac{ML} approaches to moment closures have been proposed. They include low-dimensional generalized moment representations~\cite{han2019uniformly}, direct prediction of closure terms from the resolved moments~\cite{scoggins2021sprays,bois2022eulerpoisson}, invariant moment closures~\cite{li2023invariance}, and approximations of entropy-based closures through ansatz coefficients~\cite{porteous2023structure}, convex entropy potentials~\cite{schotthofer2021convex}, and regularized entropy minimization~\cite{schotthofer2025regularized}. Gradient-based closures model the spatial derivative of the unclosed moment instead of the moment itself~\cite{huang2022gradient}. Subsequent work guaranteed hyperbolicity and bounded the characteristic speeds of such closures in one spatial dimension~\cite{huang2023global,huang2023characteristic}. These closures were recently extended to multidimensional moment systems~\cite{huang2026series4}. Our previous work~\cite{kim2026hyperbolic} constructed a neural closure for the two-dimensional $M_1$ system with guaranteed hyperbolicity. That closure, however, does not bound the characteristic speeds by the speed of light. To the best of our knowledge, no existing \ac{ML} closure guarantees a bound on the characteristic speeds in multiple spatial dimensions.

In multiple spatial dimensions, bounding the characteristic speeds is particularly difficult. The bound must hold for a continuum of directions. For a direction $\nn=(\cos\theta,\sin\theta)$, the characteristic speeds are the eigenvalues of $A(\nn)=\cos\theta\,A_x+\sin\theta\,A_y$. These eigenvalues are not determined by the speeds in the coordinate directions. A simple example shows this. Let
\begin{equation}
A_x=A_y=\begin{bmatrix}1&0\\0&0\end{bmatrix}.
\label{eq:intro_example}
\end{equation}
Both matrices are symmetric. The system is therefore hyperbolic in every direction. Its speeds in the $x$ and $y$ directions are $0$ and $1$, within the speed of light. In the direction $\nn=(\cos\theta,\sin\theta)$ with $0\le\theta\le\pi/2$, however,
\begin{equation}
A(\nn)=\begin{bmatrix}\cos\theta+\sin\theta&0\\0&0\end{bmatrix},
\qquad
\lambda_{\max}(\theta)=\cos\theta+\sin\theta=\sqrt2\,\sin\Bigl(\theta+\frac\pi4\Bigr).
\label{eq:intro_example_speed}
\end{equation}
The largest speed thus equals one only in the coordinate directions $\theta=0$ and $\theta=\pi/2$, exceeds one for every $\theta\in(0,\pi/2)$, and reaches $\sqrt2$ at $\theta=\pi/4$. A speed bound verified in the coordinate directions, or at the face normals of any particular mesh, therefore does not imply the bound in the remaining directions, even for a hyperbolic system. A guarantee for all directions must constrain $A_x$ and $A_y$ jointly.

In this work, we construct a hyperbolic neural (HN) closure for moment systems that guarantees hyperbolicity and the speed-of-light bound in every direction, without conditions tailored to a particular parameterization. We build on symmetrization theory for hyperbolic systems~\cite{dafermos2005hyperbolic,tadmor2016entropy}. Unlike entropy-based formulations such as SymCLaw~\cite{liu2026parametric}, the method does not derive hyperbolicity from a learned entropy function. Instead, we adopt the gradient formulation, in which the network predicts the coefficient matrices of the quasilinear moment system. The closure-dependent rows of these matrices are constructed in symmetric form through a common symmetric positive definite inverse symmetrizer. The transport rows of the moment system are kept exact. Every directional matrix is then similar to a symmetric matrix and has real eigenvalues. The symmetrizer construction and the directional wave-speed condition below hold for symmetric matrices of any size and in any spatial dimension. They therefore apply to moment systems with any number of moments. We present it for the two-dimensional $M_1$ system, which we also use in the numerical experiments.

For the wave speed, we prove that the characteristic speeds are bounded by one in every direction if and only if $W-\sum_in_iS_i\succeq0$ for every unit direction $\nn$. Here, $W$ is the inverse symmetrizer. The matrices $S_i$ are the symmetric matrices of the construction. In two spatial dimensions, the matrix Fej\'er--Riesz theorem shows that this continuum of conditions is equivalent to a single finite-dimensional linear matrix inequality (LMI) with one skew-symmetric auxiliary matrix, which defines a convex admissible set. A constraint layer maps every network output into this set by a closed-form step along a segment from a strictly feasible reference point. The closure models the pressure gradient. The matrices that satisfy the condition are therefore exactly the coefficient matrices of the discretized system. The network takes the radiation moments and dimensionless local gradient features as input. The features are frozen whenever the matrices are evaluated. The guarantees apply to the resulting frozen-feature system. The contributions of this work are as follows:

\begin{enumerate}
\item \textbf{Hyperbolicity by construction.}
A common symmetric positive definite symmetrizer makes every directional matrix similar to a symmetric matrix. Its eigenvalues are therefore real for every network output. The exact transport rows of the moment system are preserved.

\item \textbf{Wave-speed bound in every direction.}
We derive a necessary and sufficient condition for the speed-of-light bound in all directions. In two spatial dimensions, we reduce it to a single LMI using the matrix Fej\'er--Riesz theorem. A constraint layer enforces this inequality for every network output, independently of the mesh.

\item \textbf{Accurate \ac{DG} simulations.}
The learned matrices are used directly in a partially conservative \ac{DG} scheme. On the lattice, two-source, and crooked-pipe problems, the characteristic speeds stay below the speed of light. The error of the steady energy density is about $5\%$, compared with $9\%$ to $20\%$ for the Levermore and Minerbo closures.
\end{enumerate}

The remainder of this paper is organized as follows. Section~\ref{sec:problem} reviews the $M_1$ system, introduces the gradient formulation of the closure, and states the hyperbolicity and wave-speed requirements. Section~\ref{sec:method} presents the HN closure, the constraint layer, the training procedure (Algorithm~\ref{alg:training}), and the \ac{DG} solver (Algorithm~\ref{alg:dg}). Section~\ref{sec:experiments} reports numerical experiments on the lattice, two-source, and crooked-pipe problems. Section~\ref{sec:conclusion} concludes the paper.

\section{Preliminaries}\label{sec:problem}
In this section, we formulate the problem by first reviewing the \ac{RTE} and deriving the moment system using the $M_1$ method. We then describe the closure problem and discuss the challenges of preserving \textit{hyperbolicity} and enforcing \textit{wave-speed bounds} when constructing \ac{ML} closures.

\subsection{Radiative transfer equation and the \texorpdfstring{$M_1$}{M1} moment method}
We consider gray radiation in a static medium and use units in which the speed of light is one. The specific intensity $I(\mathbf x,\boldsymbol\Omega,t)$ at position $\mathbf x$ and direction $\boldsymbol\Omega\in\mathbb S^2$ satisfies the \ac{RTE}~\cite{murchikova2017analytic}
\begin{equation}
\frac{\partial I}{\partial t}+\boldsymbol\Omega\cdot\nabla_{\mathbf x}I
=-\sigma_t I+\frac{\sigma_s}{4\pi}\int_{\mathbb S^2}I\,d\boldsymbol\Omega'+\frac{Q}{4\pi},
\label{eq:rte}
\end{equation}
with the absorption, scattering, and total coefficients $\sigma_a$, $\sigma_s$, and $\sigma_t=\sigma_a+\sigma_s$ and an isotropic source $Q$. The intensity depends on three spatial and two angular variables. Eq.~\eqref{eq:rte} is therefore expensive to solve directly. Moment methods instead evolve a few angular averages of $I$. The first three moments are the energy density, the flux, and the pressure tensor,
\begin{equation}
E=\int_{\mathbb S^2}I\,d\boldsymbol\Omega,
\qquad
\mathbf F=\int_{\mathbb S^2}\boldsymbol\Omega\,I\,d\boldsymbol\Omega,
\qquad
\mathbf P=\int_{\mathbb S^2}\boldsymbol\Omega\otimes\boldsymbol\Omega\,I\,d\boldsymbol\Omega .
\label{eq:moments}
\end{equation}
Integrating Eq.~\eqref{eq:rte} over all directions, and integrating it again after multiplication by $\boldsymbol\Omega$, yields
\begin{equation}
\frac{\partial E}{\partial t}+\nabla_{\mathbf x}\cdot\mathbf F=-\sigma_aE+Q,
\qquad
\frac{\partial \mathbf F}{\partial t}+\nabla_{\mathbf x}\cdot\mathbf P=-\sigma_t\mathbf F.
\label{eq:moment_equations}
\end{equation}
Isotropic scattering conserves energy and produces no net flux. It therefore drops out of the energy equation. The equation for $\mathbf F$ contains the next moment $\mathbf P$. As a result, the system is not closed. Every truncation of the moment hierarchy leads to this situation. A closure must express the highest moment in terms of the evolved ones.

The $M_1$ closure prescribes $\mathbf P$ as a local function of $E$ and $\mathbf F$. It is convenient to write it through the Eddington tensor $\mathbf D=\mathbf P/E$, which depends only on the normalized flux $\mathbf F/E$. With the flux factor $f=\|\mathbf F\|/E\in[0,1]$ and the unit flux direction $\mathbf n=\mathbf F/\|\mathbf F\|$, the classical form is
\begin{equation}
\mathbf D=\frac{1-\chi(f)}{2}\,\mathbf I+\frac{3\chi(f)-1}{2}\,\mathbf n\otimes\mathbf n,
\label{eq:eddington_tensor}
\end{equation}
where the scalar Eddington factor $\chi(f)$ equals the component of $\mathbf D$ along $\mathbf n$. Two limits fix the endpoints of $\chi$. An isotropic intensity ($f=0$) gives $\chi=\tfrac13$ and $\mathbf P=\tfrac13E\,\mathbf I$. A beam in a single direction ($f=1$) gives $\chi=1$ and $\mathbf P=E\,\mathbf n\otimes\mathbf n$. Analytical closures differ in how $\chi$ interpolates between these limits~\cite{murchikova2017analytic}. The Levermore closure~\cite{levermore1984relating} uses
\begin{equation}
\chi_{\mathrm{Lev}}(f)=\frac{3+4f^2}{5+2\sqrt{4-3f^2}}.
\label{eq:Levermore}
\end{equation}
The Kershaw, Wilson, Minerbo, and Janka closures use other functions of $f$. In every case, $\mathbf P$ depends on the local state only through $E$ and $\mathbf F/E$.

In this work, the problems are posed in the $(x,y)$ plane and are invariant in the third direction. The photons still move in all directions of $\mathbb S^2$. Only the in-plane components $E$, $F_x$, $F_y$, $P_{xx}$, $P_{xy}$, and $P_{yy}$ then enter Eq.~\eqref{eq:moment_equations}. Equation~\eqref{eq:eddington_tensor} is applied with the $2\times2$ identity and the in-plane flux direction. In particular, the isotropic limit gives $P_{xx}=P_{yy}=\tfrac13E$. Collecting the evolved variables into $\uu=(E,F_x,F_y)^{\mathsf T}$, the closure problem is to define the map $\uu\mapsto(P_{xx},P_{xy},P_{yy})$, or, in the formulation used below, the derivatives of these components that appear in Eq.~\eqref{eq:moment_equations}.

\subsection{Gradient formulation of the closure}
The moment equations do not require the pressure tensor itself, but only its divergence. Written in components for $\uu=(E,F_x,F_y)^{\mathsf T}$, Eq.~\eqref{eq:moment_equations} reads
\begin{equation}
\begin{aligned}
\partial_t E+\partial_xF_x+\partial_yF_y&=-\sigma_aE+Q,\\
\partial_t F_x+\partial_xP_{xx}+\partial_yP_{xy}&=-\sigma_tF_x,\\
\partial_t F_y+\partial_xP_{xy}+\partial_yP_{yy}&=-\sigma_tF_y,
\end{aligned}
\label{eq:m1_2d_sources}
\end{equation}
Following the gradient-based closure approach~\cite{huang2022gradient}, we model the four pressure derivatives that appear in Eq.~\eqref{eq:m1_2d_sources} as linear combinations of the derivatives of the resolved moments,
\begin{equation}
\begin{aligned}
\partial_xP_{xx}&\approx\mathbf a_{xx}(\uu)^{\mathsf T}\partial_x\uu,&\qquad
\partial_xP_{xy}&\approx\mathbf a_{xy}(\uu)^{\mathsf T}\partial_x\uu,\\
\partial_yP_{xy}&\approx\mathbf a_{xy}(\uu)^{\mathsf T}\partial_y\uu,&\qquad
\partial_yP_{yy}&\approx\mathbf a_{yy}(\uu)^{\mathsf T}\partial_y\uu,
\end{aligned}
\label{eq:gradient_closure}
\end{equation}
with $\mathbf a_{xx},\mathbf a_{xy},\mathbf a_{yy}\in\R^3$. Substitution into Eq.~\eqref{eq:m1_2d_sources} gives the quasilinear system
\begin{equation}
\partial_t\uu+A_x(\uu)\,\partial_x\uu+A_y(\uu)\,\partial_y\uu=\mathbf s(\uu),
\qquad
A_x=
\begin{bmatrix}
0&1&0\\
\multicolumn{3}{c}{\mathbf a_{xx}^{\mathsf T}}\\
\multicolumn{3}{c}{\mathbf a_{xy}^{\mathsf T}}
\end{bmatrix},
\qquad
A_y=
\begin{bmatrix}
0&0&1\\
\multicolumn{3}{c}{\mathbf a_{xy}^{\mathsf T}}\\
\multicolumn{3}{c}{\mathbf a_{yy}^{\mathsf T}}
\end{bmatrix},
\label{eq:quasilinear_m1}
\end{equation}
with $\mathbf s(\uu)=(-\sigma_aE+Q,-\sigma_tF_x,-\sigma_tF_y)^{\mathsf T}$. The closure problem is thus the construction of the coefficient maps $\uu\mapsto(A_x(\uu),A_y(\uu))$, whose first rows are fixed by the exact energy flux.

For a conservative closure $\mathbf P(\uu)$, the rows are gradients, $\mathbf a_{xx}=\nabla_{\uu}P_{xx}$, $\mathbf a_{xy}=\nabla_{\uu}P_{xy}$, and $\mathbf a_{yy}=\nabla_{\uu}P_{yy}$. The matrices $A_x,A_y$ are then the flux Jacobians. In the gradient formulation, the rows are modeled directly and need not be gradients of scalar functions. This has three consequences. First, the matrices whose spectra are analyzed in Section~\ref{sec:method} are exactly the matrices of the system that is discretized. No pressure tensor is reconstructed by integrating a learned Jacobian field. Second, the energy equation remains in conservation form. The two momentum equations, in contrast, are in nonconservative form. For discontinuous solutions, the nonconservative products are defined by a family of paths in state space~\cite{dal1995definition}. We use straight segments in $\uu$, both for training (Section~\ref{sec:training}) and in the discretization (Section~\ref{sec:path_dg}). Third, the same row $\mathbf a_{xy}$ appears in both coordinate matrices, which is a linear constraint on the closure (Section~\ref{sec:mixed_pressure}).

The pressure $\mathbf P$ is homogeneous of degree one in $\uu$. Its derivatives are therefore homogeneous of degree zero. The coefficient maps thus depend on the state only through the flux vector $\mathbf f:=\mathbf F/E$.

The closure relation at a given state also depends on the local transport regime. We therefore supply the dimensionless local gradients
\begin{equation}
\boldsymbol\gamma=\frac{1}{\sigma_tE}\bigl(\partial_xE,\partial_yE,\partial_xF_x,\partial_yF_x,\partial_xF_y,\partial_yF_y\bigr)^{\mathsf T},
\label{eq:gradient_features}
\end{equation}
standardized by their mean and standard deviation over the training data, as additional inputs and write $A_i=A_i(\uu;\boldsymbol\gamma)$. Treating $\boldsymbol\gamma$ as a function of $\nabla\uu$ in the partial differential equation would destroy the quasilinear structure of the system. In one dimension, for example, $\partial_t\uu+A(\uu,\mathbf q)\mathbf q=\mathbf 0$ with $\mathbf q=\partial_x\uu$ has the principal matrix
\begin{equation}
B_{ij}=A_{ij}+\sum_{k}\frac{\partial A_{ik}}{\partial q_j}\,q_k.
\label{eq:principal_with_gradient}
\end{equation}
The second term is not controlled by a constraint on $A$. We therefore use $\boldsymbol\gamma$ as a frozen feature. It is computed from the current numerical solution and held fixed whenever the coefficient matrices are evaluated (Sections~\ref{sec:training} and~\ref{sec:path_dg}). All hyperbolicity and wave-speed statements in this paper refer to the frozen-feature system
\begin{equation}
\partial_t\uu+A_x(\uu;\boldsymbol\gamma)\,\partial_x\uu+A_y(\uu;\boldsymbol\gamma)\,\partial_y\uu=\mathbf s(\uu),\qquad\boldsymbol\gamma\ \text{fixed},
\label{eq:frozen_feature_system}
\end{equation}
which is quasilinear for every fixed $\boldsymbol\gamma$. They do not extend to the system in which $\boldsymbol\gamma$ is replaced by $\nabla\uu$, nor to the convergence of the iteration that updates the features.

\subsection{Hyperbolicity and the wave-speed bound}\label{sec:hyperbolicity_requirement}
For a unit spatial direction $\nn=(n_x,n_y)^{\mathsf T}$, the characteristic speeds of Eq.~\eqref{eq:quasilinear_m1} are the eigenvalues of the directional matrix
\begin{equation}
A(\uu;\nn)=n_xA_x(\uu)+n_yA_y(\uu).
\label{eq:directional_matrix_problem}
\end{equation}
Hyperbolicity at $\uu$ requires real eigenvalues and a complete set of eigenvectors of $A(\uu;\nn)$ for every $\nn$~\cite{dafermos2005hyperbolic,godlewski2013numerical}. In addition, radiation propagates at the speed of light, which is one in the normalized units used here. The physically admissible characteristic speeds therefore satisfy
\begin{equation}
|\lambda_j(A(\uu;\nn))|\le1,\qquad j=1,2,3,\qquad\forall\,\nn\in\mathbb S^1.
\label{eq:speed_requirement_problem}
\end{equation}
Analytical closures such as the Levermore closure satisfy both properties. A closure obtained by regression has no reason to satisfy either of them. Two features make the requirement difficult to enforce in more than one spatial dimension. First, the condition must hold for a continuum of directions. Checking the coordinate directions or the face normals of a particular mesh is therefore not sufficient on general meshes. Second, $A_x$ and $A_y$ do not commute in general. Hence, the spectrum of $A(\uu;\nn)$ is not determined by the spectra of the coordinate matrices. Soft penalties evaluated at sampled states and directions reduce violations but do not exclude them. In a \ac{DG} discretization, the interface dissipation and the admissible time step both depend on the largest characteristic speed. A bound that holds by construction gives a uniform upper bound on the characteristic speeds that enter both.

\section{Proposed methodology: Hyperbolic neural closure}\label{sec:method}


\subsection{Hyperbolicity through a common symmetrizer}

Consider the two-dimensional $M_1$ state
\[
\uu=(E,F_x,F_y)^{\mathsf T}\in\R^3.
\]
In normalized units, the physical propagation-speed limit is one. The first transport equation is fixed by the radiative fluxes. The first rows of the coefficient matrices in Eq.~\eqref{eq:quasilinear_m1} are therefore
\[
F_x^{\mathrm{M1}}=
\begin{bmatrix}
0&1&0
\end{bmatrix},
\qquad
F_y^{\mathrm{M1}}=
\begin{bmatrix}
0&0&1
\end{bmatrix}.
\]
Hence the admissible coefficient matrices have the structure
\[
A_x=
\begin{bmatrix}
0&1&0\\
*&*&*\\
*&*&*
\end{bmatrix},
\qquad
A_y=
\begin{bmatrix}
0&0&1\\
*&*&*\\
*&*&*
\end{bmatrix},
\]
where only the lower two rows are closure-dependent.

We introduce a common symmetric positive definite inverse symmetrizer
\begin{equation}
W=H^{-1}
=
\begin{bmatrix}
\alpha&p^{\mathsf T}\\
p&K
\end{bmatrix}
\succ0,
\qquad
p=
\begin{bmatrix}
p_x\\
p_y
\end{bmatrix},
\qquad
K=K^{\mathsf T}\in\R^{2\times2}.
\label{eq:W_M1}
\end{equation}
Let $e_x=(1,0)^{\mathsf T}$ and $e_y=(0,1)^{\mathsf T}$. The first rows of $A_x$ and $A_y$ are fixed. Consequently, the first rows of
\[
S_x:=A_xW,
\qquad
S_y:=A_yW
\]
are determined exactly as
\[
F_x^{\mathrm{M1}}W
=
\begin{bmatrix}
p_x&(Ke_x)^{\mathsf T}
\end{bmatrix},
\qquad
F_y^{\mathrm{M1}}W
=
\begin{bmatrix}
p_y&(Ke_y)^{\mathsf T}
\end{bmatrix}.
\]
We therefore define the symmetric completions
\begin{equation}
S_x=
\begin{bmatrix}
p_x&(Ke_x)^{\mathsf T}\\
Ke_x&R_x
\end{bmatrix},
\qquad
S_y=
\begin{bmatrix}
p_y&(Ke_y)^{\mathsf T}\\
Ke_y&R_y
\end{bmatrix},
\qquad
R_x=R_x^{\mathsf T},\quad R_y=R_y^{\mathsf T}.
\label{eq:Sxy_M1}
\end{equation}
The coefficient matrices are reconstructed as
\begin{equation}
A_x=S_xH=S_xW^{-1},
\qquad
A_y=S_yH=S_yW^{-1}.
\label{eq:Axy_recovery}
\end{equation}
Let $e_0,e_1,e_2$ denote the standard basis of $\R^3$, with indices starting from zero. The first rows of $S_x$ and $S_y$ are exactly $F_x^{\mathrm{M1}}W$ and $F_y^{\mathrm{M1}}W$. Equation~\eqref{eq:Axy_recovery} therefore gives
\[
e_0^{\mathsf T}A_x=F_x^{\mathrm{M1}},
\qquad
e_0^{\mathsf T}A_y=F_y^{\mathrm{M1}}
\]
identically. Thus the known $M_1$ transport structure is preserved for every admissible choice of $W$, $R_x$, and $R_y$.

\label{sec:mixed_pressure}
In Eq.~\eqref{eq:quasilinear_m1}, the third row of $A_x$ and the second row of $A_y$ both model the derivatives of the mixed pressure $P_{xy}$. We therefore require
\begin{equation}
e_2^{\mathsf T}A_x=e_1^{\mathsf T}A_y.
\label{eq:mixed_row_A}
\end{equation}
Both matrices use the same factor $W^{-1}$ in Eq.~\eqref{eq:Axy_recovery}. Equation~\eqref{eq:mixed_row_A} is therefore equivalent to
\begin{equation}
e_2^{\mathsf T}S_x=e_1^{\mathsf T}S_y,
\label{eq:mixed_row_S}
\end{equation}
which is linear in the closure variables. Its first entry, $(S_x)_{2,0}=(S_y)_{1,0}$, holds automatically by Eq.~\eqref{eq:Sxy_M1}. The two remaining entries require $(R_x)_{21}=(R_y)_{11}$ and $(R_x)_{22}=(R_y)_{12}$. The two lower blocks therefore share two of their entries. This constraint makes the two momentum equations use the same coefficient for the mixed pressure. It does not imply the existence of a scalar function $P_{xy}(\uu)$ whose gradient is $\mathbf a_{xy}$.


The neural closure is built around an inverse symmetrizer $W$, not around unconstrained coefficient matrices. We first specify the finite-dimensional closure variables and then impose $W\succ0$ analytically. This order makes positive definiteness a property of every finite network output, independently of the subsequent constraint layer.

Write the six independent entries of the symmetric inverse symmetrizer and the four independent entries of the lower blocks as
\begin{equation}
 W=
 \begin{bmatrix}
 w_{00}&w_{01}&w_{02}\\
 w_{01}&w_{11}&w_{12}\\
 w_{02}&w_{12}&w_{22}
 \end{bmatrix},\qquad
 R_x=
 \begin{bmatrix}
 r_1&r_2\\
 r_2&r_3
 \end{bmatrix},\qquad
 R_y=
 \begin{bmatrix}
 r_2&r_3\\
 r_3&r_4
 \end{bmatrix}.
 \label{eq:W_explicit}
\end{equation}
The ten closure variables are collected as
\begin{equation}
 \xi=
 (w_{00},w_{01},w_{02},w_{11},w_{12},w_{22},
 r_1,r_2,r_3,r_4)^{\mathsf T}\in\R^{10}.
 \label{eq:xi_vector}
\end{equation}
Substitution into Eq.~\eqref{eq:Sxy_M1} gives the two symmetric matrices explicitly:
\begin{equation}
 S_x=
 \begin{bmatrix}
 w_{01}&w_{11}&w_{12}\\
 w_{11}&r_1&r_2\\
 w_{12}&r_2&r_3
 \end{bmatrix},\qquad
 S_y=
 \begin{bmatrix}
 w_{02}&w_{12}&w_{22}\\
 w_{12}&r_2&r_3\\
 w_{22}&r_3&r_4
 \end{bmatrix}.
 \label{eq:Sxy_explicit}
\end{equation}
Thus the transport identities $e_0^{\mathsf T}S_x=e_1^{\mathsf T}W$ and $e_0^{\mathsf T}S_y=e_2^{\mathsf T}W$, and the mixed-pressure identity in Eq.~\eqref{eq:mixed_row_S}, are algebraic identities for all $\xi$, rather than losses enforced during training. The independent skew variables are parameterized by
\begin{equation}
 J=
 \begin{bmatrix}
 0&j_{12}&j_{13}\\
 -j_{12}&0&j_{23}\\
 -j_{13}&-j_{23}&0
 \end{bmatrix}.
 \label{eq:J_M1}
\end{equation}
Together with $J$, a closure tuple has thirteen real entries.

Let the reference inverse symmetrizer and its positive square root be
\begin{equation}
 W_0=\operatorname{diag}(1,\tfrac14,\tfrac14),\qquad
 L_0=W_0^{1/2}=\operatorname{diag}(1,\tfrac12,\tfrac12).
 \label{eq:spd_anchor}
\end{equation}
The network input is the flux vector $\mathbf f=\mathbf F/E$ together with the frozen features $\boldsymbol\gamma$ of Eq.~\eqref{eq:gradient_features}. This choice makes the coefficient matrices homogeneous of degree zero in $\uu$, as discussed in Section~\ref{sec:problem}. The last network layer produces a symmetric raw matrix $\widetilde E(\mathbf f,\boldsymbol\gamma)\in\mathbb S^3$ and a scalar $\widehat\tau(\mathbf f,\boldsymbol\gamma)$. For fixed $0<\rho<1$, define
\begin{equation}
 E=\frac{\widetilde E}{\sqrt{1+\|\widetilde E\|_F^2}},\qquad
 \tau=\operatorname{softplus}(\widehat\tau)+1-\log2,\qquad
 W_{\rm raw}=\tau L_0(I+\rho E)L_0.
 \label{eq:analytic_spd_W}
\end{equation}
We use $\rho=0.85$. The shift in $\tau$ gives $\tau=1$ at zero network output. We now show step by step that $W_{\rm raw}\succ0$ for every finite network output.

\emph{Step 1: bounds on $E$ and $\tau$.} The normalization in Eq.~\eqref{eq:analytic_spd_W} gives
\begin{equation}
\|E\|_F=\frac{\|\widetilde E\|_F}{\sqrt{1+\|\widetilde E\|_F^2}}<1 .
\end{equation}
Since the spectral norm of a matrix does not exceed its Frobenius norm,
\begin{equation}
\|E\|_2\le\|E\|_F<1 .
\label{eq:spd_step_norm}
\end{equation}
The softplus function is positive, $\operatorname{softplus}(x)=\log(1+e^{x})>0$. Hence $\tau>1-\log2\approx0.307>0$.

\emph{Step 2: quadratic form.} Let $q\in\R^3$ be nonzero and set $r=L_0q$. By the symmetry of $L_0$,
\begin{equation}
q^{\mathsf T}W_{\rm raw}q
=\tau\,q^{\mathsf T}L_0(I+\rho E)L_0q
=\tau\bigl(r^{\mathsf T}r+\rho\,r^{\mathsf T}Er\bigr).
\label{eq:spd_step_quadratic}
\end{equation}

\emph{Step 3: lower bound of the perturbation.} By the Rayleigh quotient of the symmetric matrix $E$,
\begin{equation}
r^{\mathsf T}Er\ \ge\ \lambda_{\min}(E)\,\|r\|_2^2\ \ge\ -\|E\|_2\,\|r\|_2^2 .
\label{eq:spd_step_rayleigh}
\end{equation}
Substituting Eq.~\eqref{eq:spd_step_rayleigh} into Eq.~\eqref{eq:spd_step_quadratic} and using Eq.~\eqref{eq:spd_step_norm} gives
\begin{equation}
q^{\mathsf T}W_{\rm raw}q
\ \ge\ \tau\bigl(1-\rho\|E\|_2\bigr)\|r\|_2^2
\ >\ \tau(1-\rho)\|r\|_2^2 .
\label{eq:spd_step_bound}
\end{equation}

\emph{Step 4: return to $q$.} Using $L_0^2=W_0$, we obtain
\begin{equation}
\|r\|_2^2=q^{\mathsf T}L_0^2q=q^{\mathsf T}W_0q\ \ge\ \lambda_{\min}(W_0)\|q\|_2^2=\tfrac14\|q\|_2^2 .
\label{eq:spd_step_r}
\end{equation}
Combining Eqs.~\eqref{eq:spd_step_bound} and~\eqref{eq:spd_step_r},
\begin{equation}
q^{\mathsf T}W_{\rm raw}q\ >\ \tau(1-\rho)\lambda_{\min}(W_0)\|q\|_2^2
=\tfrac14\,\tau(1-\rho)\|q\|_2^2\ >\ 0 .
\label{eq:analytic_spd_proof}
\end{equation}
For $\tau>0$ and $\rho<1$, the right-hand side is positive for every nonzero $q$. Therefore $W_{\rm raw}\succ0$ for every finite network output, with
\begin{equation}
 \lambda_{\min}(W_{\rm raw})>\tau(1-\rho)\lambda_{\min}(W_0).
 \label{eq:spd_lower_bound}
\end{equation}


For a unit spatial direction
\[
\nn=(n_x,n_y)^{\mathsf T}\in\mathbb S^1,
\qquad
n_x^2+n_y^2=1,
\]
define
\begin{equation}
A(\uu;\nn):=n_xA_x(\uu)+n_yA_y(\uu),
\qquad
S(\uu;\nn):=n_xS_x(\uu)+n_yS_y(\uu).
\label{eq:directional_AS}
\end{equation}
With the common symmetrizer $H=W^{-1}$ of both coefficient matrices,
\begin{equation}
A(\uu;\nn)=S(\uu;\nn)H(\uu).
\label{eq:A_SH}
\end{equation}
The symmetry of $S_x$ and $S_y$ makes $S(\uu;\nn)$ symmetric for every direction. Therefore
\begin{equation}
B(\uu;\nn)
:=
H^{1/2}A(\uu;\nn)H^{-1/2}
=
H^{1/2}S(\uu;\nn)H^{1/2}
\label{eq:similarity}
\end{equation}
is real and symmetric. Hence $A(\uu;\nn)$ is similar to a real symmetric matrix for every $\nn$, so it has real eigenvalues and a complete eigenbasis. The common positive definite symmetrizer therefore guarantees directional hyperbolicity independently of the wave-speed constraint.

\subsection{Wave-speed bound in every direction}

The physical requirement for the normalized $M_1$ system is
\begin{equation}
-1\le \lambda_j\bigl(A(\uu;\nn)\bigr)\le 1,
\qquad
j=1,2,3,
\qquad
\forall\,\nn\in\mathbb S^1.
\label{eq:wave_speed_requirement}
\end{equation}
The similar matrices $A(\uu;\nn)$ and $B(\uu;\nn)$ have the same eigenvalues. The symmetric representation in Eq.~\eqref{eq:similarity} converts the spectral condition into a matrix inequality.

\begin{theorem}[Exact directional matrix inequality]\label{thm:directional_matrix_inequality}
Let $W\succ0$ and let $S_x,S_y$ be symmetric. The following statements are equivalent:
\begin{enumerate}
    \item Every directional characteristic speed satisfies Eq.~\eqref{eq:wave_speed_requirement}.
    \item For every unit direction $\nn=(n_x,n_y)^{\mathsf T}\in\mathbb S^1$,
    \begin{equation}
    W-n_xS_x-n_yS_y\succeq0.
    \label{eq:directional_W_minus_S}
    \end{equation}
    \item For every $\theta\in[0,2\pi)$,
    \begin{equation}
    T(\theta)
    :=
    W-\cos\theta\,S_x-\sin\theta\,S_y
    \succeq0.
    \label{eq:T_theta}
    \end{equation}
\end{enumerate}
\end{theorem}

\begin{proof}
Let $S(\nn)=n_xS_x+n_yS_y$ and
\[
B(\nn)=H^{1/2}S(\nn)H^{1/2},
\qquad H=W^{-1}.
\]
For the symmetric matrix $B(\nn)$, Eq.~\eqref{eq:wave_speed_requirement} is equivalent to
\[
-I\preceq B(\nn)\preceq I
\qquad
\forall\,\nn\in\mathbb S^1.
\]
The upper inequality $B(\nn)\preceq I$ is equivalent, by congruence with $W^{1/2}=H^{-1/2}$, to
\[
S(\nn)\preceq W,
\]
which is precisely Eq.~\eqref{eq:directional_W_minus_S}. Conversely, if Eq.~\eqref{eq:directional_W_minus_S} holds for every $\nn$, then it also holds for $-\nn$. Hence
\[
W-S(\nn)\succeq0,
\qquad
W+S(\nn)=W-S(-\nn)\succeq0.
\]
Congruence with $H^{1/2}$ yields
\[
-I\preceq B(\nn)\preceq I,
\]
which gives Eq.~\eqref{eq:wave_speed_requirement}. Finally, every unit direction in two dimensions can be written as $\nn=(\cos\theta,\sin\theta)^{\mathsf T}$. Statements 2 and 3 are therefore two parameterizations of the same condition.
\end{proof}

Theorem~\ref{thm:directional_matrix_inequality} removes the absolute-value and eigenvalue operations entirely. Exact wave-speed admissibility is equivalent to positivity of the degree-one matrix-valued trigonometric polynomial $T(\theta)$ for every angle.

\label{sec:full12_lmi}

The condition in Eq.~\eqref{eq:T_theta} is still indexed by a continuum of angles. In two spatial dimensions, however, it can be replaced by a single finite-dimensional LMI. The tool is the matrix version of the Fej\'er--Riesz theorem, which we state first~\cite{rosenblum1968vectorial,dritschel2010operator}.

\begin{theorem}[Matrix Fej\'er--Riesz theorem]\label{thm:fejer_riesz}
Let
\begin{equation}
Q(z)=\sum_{k=-n}^{n}Q_k\,z^{k},\qquad Q_k\in\mathbb C^{m\times m},\quad Q_{-k}=Q_k^{*},
\label{eq:matrix_trig_poly}
\end{equation}
be a matrix-valued trigonometric polynomial of degree $n$, and suppose that $Q(e^{i\theta})\succeq0$ for every $\theta\in[0,2\pi)$. Then there exists a matrix polynomial
\begin{equation}
P(z)=\sum_{k=0}^{n}P_k\,z^{k},\qquad P_k\in\mathbb C^{m\times m},
\end{equation}
of degree at most $n$ such that
\begin{equation}
Q(e^{i\theta})=P(e^{i\theta})^{*}\,P(e^{i\theta})\qquad\forall\,\theta\in[0,2\pi).
\label{eq:fejer_riesz_factorization}
\end{equation}
\end{theorem}

The essential point for us is that the degree of the factor $P$ does not exceed that of $Q$. The matrix $T(\theta)$ in Eq.~\eqref{eq:T_theta} has degree one. Its factor therefore has only two coefficient matrices. The resulting certificate is therefore finite.

\begin{theorem}[Exact LMI representation]\label{thm:full12_lmi_representation}
Let $W,S_x,S_y\in\R^{m\times m}$ be symmetric with $W\succ0$. The following statements are equivalent:
\begin{enumerate}
    \item
    \begin{equation}
    W-\cos\theta\,S_x-\sin\theta\,S_y\succeq0
    \qquad
    \forall\,\theta\in[0,2\pi).
    \label{eq:all_theta_psd}
    \end{equation}
    \item There exists a real skew-symmetric matrix
    \begin{equation}
    J\in\R^{m\times m},
    \qquad
    J^{\mathsf T}=-J,
    \label{eq:J_skew}
    \end{equation}
    such that
    \begin{equation}
    \Gmat(W,S_x,S_y,J)
    :=
    \begin{bmatrix}
    W-S_x & -S_y+J\\
    -S_y-J & W+S_x
    \end{bmatrix}
    \succeq0.
    \label{eq:exact_LMI}
    \end{equation}
\end{enumerate}
\end{theorem}

\begin{proof}
We first prove that Eq.~\eqref{eq:exact_LMI} implies Eq.~\eqref{eq:all_theta_psd}. For any $q\in\R^m$, positivity of $\Gmat$ gives
\begin{align*}
0
&\le
\begin{bmatrix}
\cos\tfrac{\theta}{2}\,q\\ \sin\tfrac{\theta}{2}\,q
\end{bmatrix}^{\mathsf T}
\Gmat
\begin{bmatrix}
\cos\tfrac{\theta}{2}\,q\\ \sin\tfrac{\theta}{2}\,q
\end{bmatrix}\\
&=
\cos^2\tfrac{\theta}{2}\, q^{\mathsf T}(W-S_x)q
+\sin^2\tfrac{\theta}{2}\, q^{\mathsf T}(W+S_x)q\\
&\quad
+\cos\tfrac{\theta}{2}\sin\tfrac{\theta}{2}\,q^{\mathsf T}\bigl[(-S_y+J)+(-S_y-J)\bigr]q\\
&=
q^{\mathsf T}
\left[
W+\Bigl(\sin^2\tfrac{\theta}{2}-\cos^2\tfrac{\theta}{2}\Bigr)S_x-2\cos\tfrac{\theta}{2}\sin\tfrac{\theta}{2}\,S_y
\right]q.
\end{align*}
Using
\[
\sin^2\tfrac{\theta}{2}-\cos^2\tfrac{\theta}{2}=-\cos\theta,
\qquad
2\cos\tfrac{\theta}{2}\sin\tfrac{\theta}{2}=\sin\theta,
\]
we obtain
\[
0\le
q^{\mathsf T}
\left[
W-\cos\theta\,S_x-\sin\theta\,S_y
\right]q
\qquad
\forall\,q,
\]
which proves Eq.~\eqref{eq:all_theta_psd}.

For the converse, assume Eq.~\eqref{eq:all_theta_psd}. We construct $J$ in four steps.

\emph{Step 1: $T$ as a trigonometric polynomial.} With $\cos\theta=\tfrac12(e^{i\theta}+e^{-i\theta})$ and $\sin\theta=\tfrac1{2i}(e^{i\theta}-e^{-i\theta})$,
\begin{equation}
T(\theta)=Q_0+Q_1e^{i\theta}+Q_1^{*}e^{-i\theta},
\qquad
Q_0=W,\qquad Q_1=-\tfrac12\bigl(S_x-iS_y\bigr),
\label{eq:T_as_trig_poly}
\end{equation}
where $Q_1^{*}=-\tfrac12(S_x+iS_y)$ follows from the symmetry of the real matrices $S_x$ and $S_y$. Thus $T$ is a matrix trigonometric polynomial of degree one and is positive semidefinite for every $\theta$ by assumption.

\emph{Step 2: spectral factorization.} By Theorem~\ref{thm:fejer_riesz}, there are $P_0,P_1\in\mathbb C^{m\times m}$ such that
\begin{equation}
T(\theta)=\bigl(P_0+P_1e^{i\theta}\bigr)^{*}\bigl(P_0+P_1e^{i\theta}\bigr).
\label{eq:T_factor}
\end{equation}

\emph{Step 3: removal of the phase.} Multiplying the factor by the scalar $e^{-i\theta/2}$, which has modulus one, does not change the product in Eq.~\eqref{eq:T_factor}. The new factor is
\begin{equation}
M(\theta):=e^{-i\theta/2}\bigl(P_0+P_1e^{i\theta}\bigr)
=P_0e^{-i\theta/2}+P_1e^{i\theta/2}
=C\cos\tfrac{\theta}{2}+i\,D\sin\tfrac{\theta}{2},
\label{eq:half_angle_complex}
\end{equation}
with $C=P_0+P_1$ and $D=P_1-P_0$, and $T(\theta)=M(\theta)^{*}M(\theta)$. We now separate real and imaginary parts. For a complex matrix $M=X+iY$ with real $X,Y$,
\[
M^{*}M=\bigl(X^{\mathsf T}X+Y^{\mathsf T}Y\bigr)+i\bigl(X^{\mathsf T}Y-Y^{\mathsf T}X\bigr).
\]
The matrix $T(\theta)$ is real. The imaginary part therefore vanishes, which leaves $T(\theta)=X^{\mathsf T}X+Y^{\mathsf T}Y$. From Eq.~\eqref{eq:half_angle_complex}, $X=(\mathrm{Re}\,C)\cos\tfrac{\theta}{2}-(\mathrm{Im}\,D)\sin\tfrac{\theta}{2}$ and $Y=(\mathrm{Im}\,C)\cos\tfrac{\theta}{2}+(\mathrm{Re}\,D)\sin\tfrac{\theta}{2}$. Stacking $X$ and $Y$ gives the real $2m\times m$ matrices
\begin{equation}
A=\begin{bmatrix}\mathrm{Re}\,C\\ \mathrm{Im}\,C\end{bmatrix},
\qquad
B=\begin{bmatrix}-\mathrm{Im}\,D\\ \mathrm{Re}\,D\end{bmatrix},
\label{eq:half_angle_AB}
\end{equation}
and
\begin{equation}
T(\theta)=\Bigl(A\cos\tfrac{\theta}{2}+B\sin\tfrac{\theta}{2}\Bigr)^{\mathsf T}\Bigl(A\cos\tfrac{\theta}{2}+B\sin\tfrac{\theta}{2}\Bigr).
\label{eq:half_angle_factorization}
\end{equation}

\emph{Step 4: matching coefficients.} Expanding Eq.~\eqref{eq:half_angle_factorization} and using $\cos^2\tfrac{\theta}{2}=\tfrac12(1+\cos\theta)$, $\sin^2\tfrac{\theta}{2}=\tfrac12(1-\cos\theta)$, and $2\cos\tfrac{\theta}{2}\sin\tfrac{\theta}{2}=\sin\theta$ gives
\[
T(\theta)=\tfrac12\bigl(A^{\mathsf T}A+B^{\mathsf T}B\bigr)
+\tfrac12\cos\theta\,\bigl(A^{\mathsf T}A-B^{\mathsf T}B\bigr)
+\tfrac12\sin\theta\,\bigl(A^{\mathsf T}B+B^{\mathsf T}A\bigr).
\]
Comparing the constant, cosine, and sine coefficients with $T(\theta)=W-\cos\theta\,S_x-\sin\theta\,S_y$ yields
\begin{equation}
A^{\mathsf T}A=W-S_x,
\qquad
B^{\mathsf T}B=W+S_x,
\qquad
A^{\mathsf T}B+B^{\mathsf T}A=-2S_y.
\label{eq:AB_matching}
\end{equation}
Define
\begin{equation}
J:=A^{\mathsf T}B+S_y.
\label{eq:J_from_AB}
\end{equation}
Then Eq.~\eqref{eq:AB_matching} gives
\[
J+J^{\mathsf T}
=A^{\mathsf T}B+B^{\mathsf T}A+2S_y
=0,
\]
which shows that $J$ is skew-symmetric. Moreover,
\[
-S_y+J=A^{\mathsf T}B,
\qquad
-S_y-J=B^{\mathsf T}A.
\]
Hence
\begin{align*}
\Gmat(W,S_x,S_y,J)
&=
\begin{bmatrix}
A^{\mathsf T}A&A^{\mathsf T}B\\
B^{\mathsf T}A&B^{\mathsf T}B
\end{bmatrix}
=
\begin{bmatrix}
A&B
\end{bmatrix}^{\mathsf T}
\begin{bmatrix}
A&B
\end{bmatrix}
\succeq0.
\end{align*}
Thus Eq.~\eqref{eq:exact_LMI} is necessary as well as sufficient.
\end{proof}

For the $M_1$ system, the already parameterized skew certificate in Eq.~\eqref{eq:J_M1} has three independent scalar entries.
The complete wave-speed admissible set is therefore represented by one $6\times6$ positive semidefinite constraint and three auxiliary variables. This representation characterizes admissibility. The Euclidean projection of an arbitrary neural output onto this set, however, would require a semidefinite solve at each evaluation. Section~\ref{sec:anchored_full12} instead maps every output into the set with a closed-form step along a segment.

\begin{corollary}[Wave-speed condition for the $M_1$ closure]
Let $W\succ0$ and let $S_x,S_y$ have the $M_1$ structure in Eq.~\eqref{eq:Sxy_M1}. Then
\begin{equation}
\left|\lambda_j\bigl(n_xA_x+n_yA_y\bigr)\right|\le1
\qquad
\forall\,\nn\in\mathbb S^1,
\qquad
j=1,2,3,
\label{eq:corollary_speed}
\end{equation}
if and only if there exists $J=-J^{\mathsf T}\in\R^{3\times3}$ satisfying Eq.~\eqref{eq:exact_LMI}.
\end{corollary}

\begin{remark}[Exactness of the condition]
The matrix inequality in Eq.~\eqref{eq:exact_LMI} is not a conservative sufficient condition. The auxiliary skew-symmetric matrix $J$ represents the freedom in the off-diagonal block of the Gram factorization. The existence of at least one such $J$ is equivalent to positivity of $T(\theta)$ for every direction and therefore to the complete normalized wave-speed admissible set.
\end{remark}

\begin{remark}[Number of moments and spatial dimension]
The state dimension $m$ need not equal three. The same LMI characterization applies to any real symmetric $W,S_x,S_y\in\R^{m\times m}$. The construction therefore applies to other moment systems, such as higher-order $P_N$ or $M_N$ systems, with exact transport rows and symmetrically completed closure rows. The common symmetrizer and Theorem~\ref{thm:directional_matrix_inequality} also hold in three spatial dimensions, with $\nn\in\mathbb S^2$ and $S(\nn)=n_xS_x+n_yS_y+n_zS_z$. Only the reduction to a single LMI uses the representation $\nn=(\cos\theta,\sin\theta)$ and the one-variable matrix Fej\'er--Riesz theorem. The one-variable proof does not directly extend to three spatial dimensions~\cite{dritschel2004factorization}. The constraint layer of Section~\ref{sec:anchored_full12} applies to any convex admissible set defined by LMIs, given a strictly feasible reference point.
\end{remark}

\subsection{Neural network and constraint layer}\label{sec:anchored_full12}

This subsection describes how a network output is turned into coefficient matrices that satisfy the conditions of the previous subsections. We first describe the network, then the strictly feasible reference point, and finally the largest admissible step from the reference point toward the network output.

\begin{figure}[t]
\centering
\includegraphics[width=\linewidth]{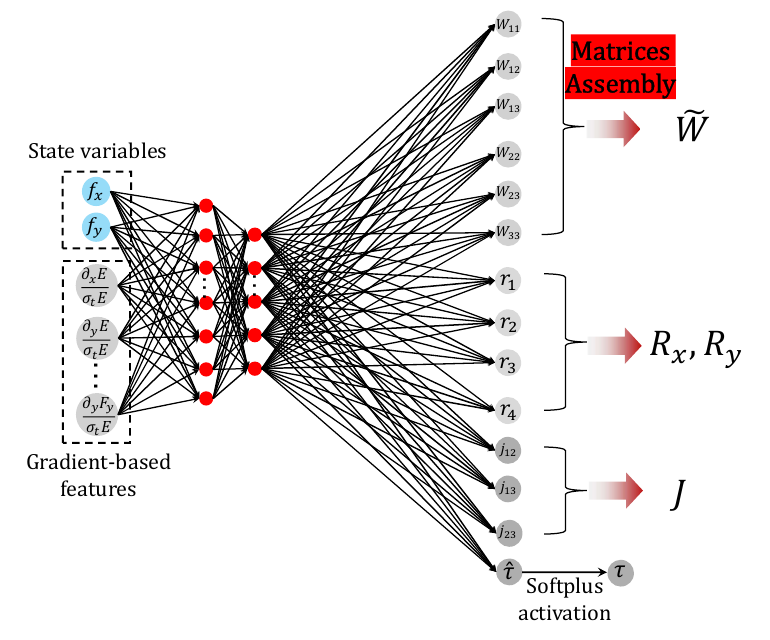}
\caption{Deep neural network of the HN closure. The state variables, through $\mathbf f=\mathbf F/E$, and the gradient features $\boldsymbol\gamma$ are mapped to the entries of $\widetilde E$ (assembled into the inverse symmetrizer), the lower-block entries $r_1,\dots,r_4$ (assembled into $R_x$ and $R_y$), the entries of the skew-symmetric matrix $J$, and the scale $\widehat\tau$, which is passed through a softplus function.}
\label{fig:dnn}
\end{figure}

Figure~\ref{fig:dnn} shows the deep neural network. Its inputs are the flux vector $\mathbf f=\mathbf F/E$, through which the state variables enter, and the six standardized gradient features $\boldsymbol\gamma$ of Eq.~\eqref{eq:gradient_features}. A fully connected network maps these inputs to fourteen unconstrained outputs, which are assembled into the matrices of the closure in four groups: six entries of the symmetric matrix $\widetilde E$, which define the inverse symmetrizer through Eq.~\eqref{eq:analytic_spd_W}; four entries $r_1,\dots,r_4$ of the lower blocks $R_x$ and $R_y$ in Eq.~\eqref{eq:W_explicit}; three entries $j_{12},j_{13},j_{23}$ of the skew-symmetric matrix $J$ in Eq.~\eqref{eq:J_M1}; and the scalar $\widehat\tau$, which gives the scale $\tau$ through the softplus function. None of these outputs is restricted by the network itself. Positive definiteness and the wave-speed bound are enforced by the assembly and by the constraint layer described below.

The outputs for $r_1,\dots,r_4$ and for the three entries of $J$ are bounded by a componentwise $\tanh$ map. The matrices $S_x,S_y$ are assembled from $W_{\rm raw}$ and these entries using Eq.~\eqref{eq:Sxy_explicit}. Hence
\[
 e_0^{\mathsf T}S_x=e_1^{\mathsf T}W_{\rm raw},
 \qquad
 e_0^{\mathsf T}S_y=e_2^{\mathsf T}W_{\rm raw},
 \qquad
 e_2^{\mathsf T}S_x=e_1^{\mathsf T}S_y
\]
hold identically, before any constraint layer. Denote the resulting unconstrained output by
\[
 z_{\rm raw}(\mathbf f,\boldsymbol\gamma)=
 (W_{\rm raw},S_{x,\rm raw},S_{y,\rm raw},J_{\rm raw}).
\]

The constraint layer moves the network output toward a fixed reference point inside the admissible set. This point is chosen analytically from the one-parameter transport-compatible family
\begin{equation}
 W_a=\operatorname{diag}(1,a,a),\qquad
 R_{x,a}=R_{y,a}=0,\qquad J_a=0,
 \qquad a>0.
 \label{eq:anchor_family}
\end{equation}
With vanishing lower-block entries, the reference point satisfies the mixed-pressure identity in Eq.~\eqref{eq:mixed_row_S}. The shared-entry assembly in Eq.~\eqref{eq:Sxy_explicit} then gives
\begin{equation}
 S_{x,a}=
 \begin{bmatrix}
 0&a&0\\
 a&0&0\\
 0&0&0
 \end{bmatrix},\qquad
 S_{y,a}=
 \begin{bmatrix}
 0&0&a\\
 0&0&0\\
 a&0&0
 \end{bmatrix}.
 \label{eq:anchor_flux_products}
\end{equation}
For every unit direction $\nn=(n_x,n_y)^{\mathsf T}$, the associated reference coefficient matrix is
\begin{equation}
 A_a(\nn)=\left(n_xS_{x,a}+n_yS_{y,a}\right)W_a^{-1}
 =
 \begin{bmatrix}
 0&n_x&n_y\\
 an_x&0&0\\
 an_y&0&0
 \end{bmatrix},
 \qquad
 \operatorname{spec}(A_a(\nn))=\{0,\pm\sqrt a\}.
 \label{eq:anchor_directional_spectrum}
\end{equation}
Thus $a<1$ is sufficient for a strict directional wave-speed margin.  The stronger LMI condition can also be checked analytically.  With $J_a=0$, the corresponding block matrix is
\begin{equation}
 \Gmat_a=
 \begin{bmatrix}
 1&-a&0&0&0&-a\\
 -a&a&0&0&0&0\\
 0&0&a&-a&0&0\\
 0&0&-a&1&a&0\\
 0&0&0&a&a&0\\
 -a&0&0&0&0&a
 \end{bmatrix}.
 \label{eq:anchor_G_explicit}
\end{equation}
Reordering its coordinates from $(1,2,3,4,5,6)$ to $(1,2,6,3,4,5)$ gives two independent $3\times3$ sectors,
\begin{equation}
 P^{\mathsf T}\Gmat_aP=
 \begin{bmatrix}
 B_a&0\\0&C_a
 \end{bmatrix},\qquad
 B_a=
 \begin{bmatrix}
 1&-a&-a\\-a&a&0\\-a&0&a
 \end{bmatrix},\qquad
 C_a=
 \begin{bmatrix}
 a&-a&0\\-a&1&a\\0&a&a
 \end{bmatrix}.
 \label{eq:anchor_block_decomposition}
\end{equation}
Both $3\times3$ sectors have characteristic polynomial
\begin{equation}
 \det(\lambda I_3-B_a)=\det(\lambda I_3-C_a)
 =(\lambda-a)\left[\lambda^2-(1+a)\lambda+a-2a^2\right].
 \label{eq:anchor_characteristic_polynomial}
\end{equation}
Consequently,
\begin{equation}
 \operatorname{spec}(\Gmat_a)=
 \left\{a,a,\lambda_-(a),\lambda_-(a),\lambda_+(a),\lambda_+(a)\right\},
 \qquad
 \lambda_\pm(a)=\frac{1+a\pm\sqrt{1-2a+9a^2}}2.
 \label{eq:anchor_G_spectrum}
\end{equation}
It follows directly that
\begin{equation}
 \Gmat_a\succeq0\ \Longleftrightarrow\ 0\leq a\leq\tfrac12,
 \qquad
 \Gmat_a\succ0\ \Longleftrightarrow\ 0<a<\tfrac12.
 \label{eq:anchor_feasible_interval}
\end{equation}
Hence every $a\in(0,\tfrac12)$ gives a strictly feasible reference point. On this interval the smallest eigenvalue is $\lambda_-(a)$.  Maximizing the strict LMI margin gives
\begin{equation}
 \frac{d}{da}\lambda_-(a)=0
 \quad\Longleftrightarrow\quad
 \sqrt{1-2a+9a^2}=9a-1
 \quad\Longleftrightarrow\quad
 a_\star=\tfrac29,
 \qquad
 \lambda_{\min}(\Gmat_{a_\star})=\tfrac19.
 \label{eq:max_margin_anchor}
\end{equation}
The implementation uses the nearby reference $a=\tfrac14$, for which $\operatorname{spec}(A_a(\nn))=\{0,\pm\tfrac12\}$ and
\begin{equation}
 \lambda_{\min}(\Gmat_{1/4})=\frac{5-\sqrt{17}}8\approx0.1096.
 \label{eq:implemented_anchor_margin}
\end{equation}
This differs from the maximum possible margin $1/9$ by less than two percent while giving $\kappa_2(W_{1/4})=4$ and an easily interpreted reference speed $1/2$.  In particular, it exceeds the margin $\varepsilon=10^{-4}$ used in the constraint layer by more than three orders of magnitude.

\label{sec:closed_form_ray}

\begin{figure}[t]
    \centering
    \includegraphics[width=\linewidth]{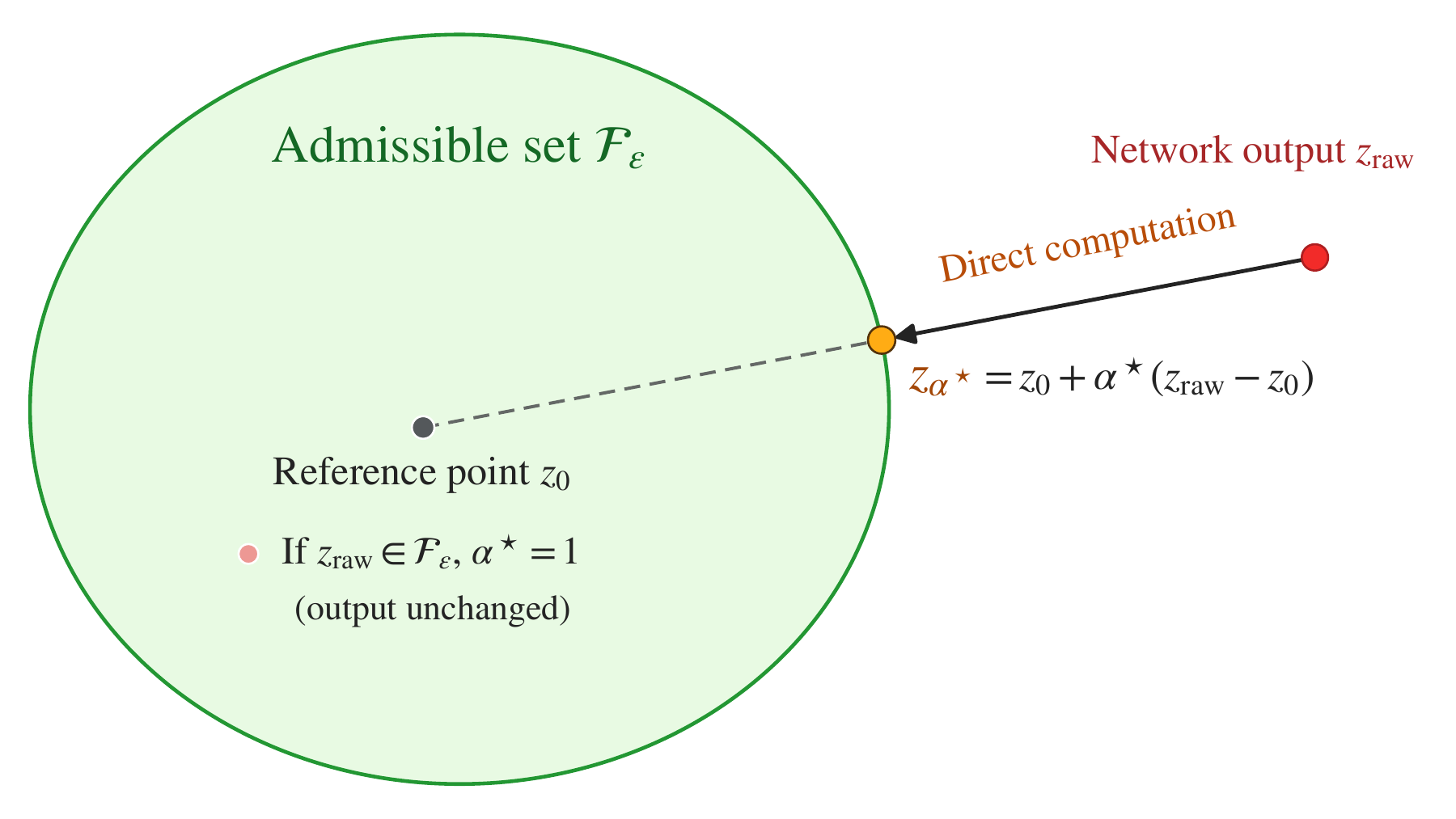}
    \caption{Constraint layer. The network output $z_{\mathrm{raw}}$ is moved along the segment toward the strictly feasible reference point $z_0$, to the largest admissible point on the segment. The point $z_{\alpha_\star}$ is computed in closed form from one symmetric eigenvalue problem per matrix inequality (Proposition~\ref{prop:closed_form_ray}).}
    \label{fig:feasibility_projection}
\end{figure}

Analytic positive definiteness of $W_{\rm raw}$ alone does not imply the all-direction LMI. The constraint layer is therefore applied \emph{after} the nonlinear neural parameterization, directly in the final matrix-entry coordinates. Let $z_0=(W_0,S_{x,0},S_{y,0},J_0)$ denote the fixed reference point of Eqs.~\eqref{eq:anchor_family}--\eqref{eq:anchor_flux_products} with $a=\tfrac14$. For a scalar $\alpha\in[0,1]$, the forward candidate is the componentwise affine interpolation
\begin{align}
 W_\alpha&=(1-\alpha)W_0+\alpha W_{\rm raw}, &
 S_{x,\alpha}&=(1-\alpha)S_{x,0}+\alpha S_{x,\rm raw}, \notag\\
 S_{y,\alpha}&=(1-\alpha)S_{y,0}+\alpha S_{y,\rm raw}, &
 J_\alpha&=(1-\alpha)J_0+\alpha J_{\rm raw}.
 \label{eq:componentwise_ray}
\end{align}
The transport identities and the mixed-pressure identity are linear equalities in these entries. Both endpoints satisfy them. Every $\alpha$ in Eq.~\eqref{eq:componentwise_ray} therefore satisfies them as well. For a margin $\varepsilon>0$, define the strictly feasible set
\begin{equation}
 \mathcal F_\varepsilon=
 \left\{(W,S_x,S_y,J):
 W\succeq\varepsilon I_3,\quad
 \Gmat(W,S_x,S_y,J)\succeq\varepsilon I_6,\quad
 J^{\mathsf T}=-J
 \right\}.
 \label{eq:strict_feasible_set}
\end{equation}
The set $\mathcal F_\varepsilon$ is convex, since it is defined by affine matrix inequalities and a linear equality. The reference point lies in its interior for $\varepsilon<\min\{\lambda_{\min}(W_0),\lambda_{\min}(\Gmat_{1/4})\}=\frac{5-\sqrt{17}}8$ by Eq.~\eqref{eq:implemented_anchor_margin}. We select the largest feasible point on the segment from $z_0$ to $z_{\rm raw}$, which is illustrated in Fig.~\ref{fig:feasibility_projection}. Every matrix in Eq.~\eqref{eq:strict_feasible_set} is affine in $\alpha$ along the segment. The largest feasible $\alpha$ is therefore available in closed form.

\begin{proposition}[Largest admissible step]\label{prop:closed_form_ray}
Let $0<\varepsilon<\frac{5-\sqrt{17}}8$ and define the constant symmetric positive definite matrices
\begin{equation}
 C_W=W_0-\varepsilon I_3,\qquad
 C_G=\Gmat(W_0,S_{x,0},S_{y,0},J_0)-\varepsilon I_6,
 \label{eq:ray_constant_matrices}
\end{equation}
and, for an unconstrained output, the symmetric matrices
\begin{equation}
 D_W=W_0-W_{\rm raw},\qquad
 D_G=\Gmat(W_0,S_{x,0},S_{y,0},J_0)-\Gmat(W_{\rm raw},S_{x,\rm raw},S_{y,\rm raw},J_{\rm raw}).
 \label{eq:ray_difference_matrices}
\end{equation}
Let
\begin{equation}
 \mu_W=\max\bigl\{\lambda_{\max}(C_W^{-1/2}D_WC_W^{-1/2}),0\bigr\},\qquad
 \mu_G=\max\bigl\{\lambda_{\max}(C_G^{-1/2}D_GC_G^{-1/2}),0\bigr\}.
 \label{eq:ray_mu}
\end{equation}
Then $\{\alpha\in[0,1]:z_\alpha\in\mathcal F_\varepsilon\}=[0,\alpha_\star]$ with
\begin{equation}
 \alpha_\star=\min\left\{1,\ \frac1{\mu_W},\ \frac1{\mu_G}\right\},
 \label{eq:alpha_star}
\end{equation}
where $1/0:=\infty$. In particular, $\alpha_\star>0$ and $z_{\alpha_\star}\in\mathcal F_\varepsilon$.
\end{proposition}

\begin{proof}
From $W_\alpha=W_0-\alpha D_W$, we have $W_\alpha-\varepsilon I_3=C_W-\alpha D_W$. Congruence with $C_W^{-1/2}$ shows that $W_\alpha\succeq\varepsilon I_3$ if and only if $I_3-\alpha\,C_W^{-1/2}D_WC_W^{-1/2}\succeq0$, that is, if and only if $\alpha\lambda\le1$ for every eigenvalue $\lambda$ of $C_W^{-1/2}D_WC_W^{-1/2}$. For $\alpha\ge0$, this holds if and only if $\alpha\mu_W\le1$. The affine map $\Gmat$ gives $\Gmat(z_\alpha)=\Gmat(z_0)-\alpha D_G$. The same argument then shows that $\Gmat(z_\alpha)\succeq\varepsilon I_6$ if and only if $\alpha\mu_G\le1$. Skew-symmetry of $J_\alpha$ holds for every $\alpha$. Intersecting the two conditions with $[0,1]$ gives Eq.~\eqref{eq:alpha_star}. Finally, the finite values of $\mu_W$ and $\mu_G$ give $\alpha_\star>0$. At $\alpha_\star$, the conditions hold, possibly with equality.
\end{proof}

Proposition~\ref{prop:closed_form_ray} replaces an iterative search for $\alpha_\star$ by one $3\times3$ and one $6\times6$ symmetric eigenvalue computation per state. The factors $C_W^{-1/2}$ and $C_G^{-1/2}$ depend only on the reference point and are computed once. For an unconstrained output that is already strictly feasible, $\mu_W,\mu_G\le1$ gives $\alpha_\star=1$. The layer then returns the network output unchanged. The coefficient matrices are finally recovered as
\begin{equation}
 A_x=S_{x,\alpha_\star}W_{\alpha_\star}^{-1},
 \qquad
 A_y=S_{y,\alpha_\star}W_{\alpha_\star}^{-1}.
 \label{eq:projected_Jacobians}
\end{equation}
The step $\alpha_\star$ is an explicit function of two extreme eigenvalues. The feasible tuple $z_{\alpha_\star}$ is thus differentiable with respect to the network output at outputs with simple extreme eigenvalues and a single active term in Eq.~\eqref{eq:alpha_star}, with $\partial\lambda_{\max}(M)/\partial M=vv^{\mathsf T}$ for the unit eigenvector $v$. We therefore train with the exact gradient of the feasible tuple, which accounts for the shortening of the segment by the constraint layer.

\begin{theorem}[Hyperbolicity and wave-speed bound of the HN closure]\label{thm:hard_admissibility}
For every finite network input $(\mathbf f,\boldsymbol\gamma)$ and every finite neural-network output, the coefficient matrices in Eq.~\eqref{eq:projected_Jacobians} preserve the $M_1$ transport rows, use a single mixed-pressure row, $e_2^{\mathsf T}A_x=e_1^{\mathsf T}A_y$, are directionally hyperbolic, and satisfy
\[
 \left|\lambda_j(n_xA_x+n_yA_y)\right|\leq1
 \qquad
 \forall\,\nn\in\mathbb S^1,\quad j=1,2,3.
\]
\end{theorem}

\begin{proof}
Proposition~\ref{prop:closed_form_ray} gives $W_{\alpha_\star}\succeq\varepsilon I_3$ and $\Gmat(z_{\alpha_\star})\succeq\varepsilon I_6$. The shared-entry construction in Eq.~\eqref{eq:Sxy_explicit} proves the transport rows and the mixed-pressure row, which are preserved along the segment. Theorem~\ref{thm:full12_lmi_representation} gives $W\pm S(\nn)\succeq0$ for every direction. Theorem~\ref{thm:directional_matrix_inequality} converts these inequalities into directional hyperbolicity and the speed interval.
\end{proof}

\subsection{Training on pressure increments}\label{sec:training}

The reference data consist of moments $(\uu_c,\mathbf P_c)$ on the cells $c$ of a Cartesian grid with spacings $h_x,h_y$. Rather than differentiating the noisy \ac{MC} pressure, we fit increments between neighboring cells. Let $B_x(\uu)\in\R^{2\times3}$ and $B_y(\uu)\in\R^{2\times3}$ denote the closure rows of $A_x$ and $A_y$, that is, the rows $(\mathbf a_{xx}^{\mathsf T};\mathbf a_{xy}^{\mathsf T})$ and $(\mathbf a_{xy}^{\mathsf T};\mathbf a_{yy}^{\mathsf T})$. For two cells $a,b$ adjacent in the $x$ direction, integrating Eq.~\eqref{eq:gradient_closure} along the straight segment
\begin{equation}
\Phi_{ab}(s)=\uu_a+s(\uu_b-\uu_a),\qquad s\in[0,1],
\label{eq:straight_path}
\end{equation}
gives the predicted increment
\begin{equation}
\widehat{\Delta\mathbf P}^{x}_{ab}
=
\left(\int_0^1B_x(\Phi_{ab}(s))\,ds\right)(\uu_b-\uu_a)
\approx
\sum_{q=1}^{N_q}\omega_q\,B_x(\Phi_{ab}(s_q))\,(\uu_b-\uu_a),
\label{eq:predicted_increment}
\end{equation}
which is compared with $\Delta\mathbf P^{x,\mathrm{ref}}_{ab}=(P_{xx},P_{xy})_b-(P_{xx},P_{xy})_a$. Here $(s_q,\omega_q)$ are the $N_q=4$ Gauss--Legendre nodes and weights on $[0,1]$. Pairs adjacent in the $y$ direction are treated in the same way with $B_y$ and $(P_{xy},P_{yy})$. The loss is
\begin{equation}
\mathcal L
=
\frac{1}{\sigma_{\Delta}^2}\,\frac{1}{|\mathcal E|}
\sum_{(a,b,d)\in\mathcal E}
\bigl\|\widehat{\Delta\mathbf P}^{d}_{ab}-\Delta\mathbf P^{d,\mathrm{ref}}_{ab}\bigr\|_2^2,
\label{eq:increment_loss}
\end{equation}
where $\mathcal E$ is the set of neighboring pairs with direction $d\in\{x,y\}$ and $\sigma_\Delta^2$ the variance of the reference increments. Dividing an increment by the corresponding grid spacing gives a face derivative, for example $\widehat{\partial_xP_{xx}}\approx\widehat{\Delta P}^{x}_{xx,ab}/h_x$. These derivatives are reported in Section~\ref{sec:experiments}.

\begin{algorithm}[!t]
\caption{Training procedure for the HN closure}
\label{alg:training}

\KwRequire{\ac{MC} moments $\{(\uu_c,\mathbf P_c,\sigma_{t,c})\}$ of problems $m=1,\dots,N_{\rm prob}$; reference point $z_0$ ($a=\tfrac14$); margin $\varepsilon=10^{-4}$; Gauss--Legendre rule $(s_q,\omega_q)_{q=1}^{4}$.}
\KwEnsure{HN closure $(\mathbf f,\boldsymbol\gamma)\mapsto\bigl(A_x,A_y\bigr)$.}

\textcolor{gray}{$\triangleright$ Data preparation}\;
For each problem, divide $(\uu_c,\mathbf P_c)$ by $\max_cE_c$ and remove the cells with $E_c<10^{-6}$\;
Compute the cell features $\boldsymbol\gamma_c$ and standardize them over all problems
\graycomment{By Eq.~\eqref{eq:gradient_features}}\;
Form the neighboring pairs $(a,b,d)$, the face features $\boldsymbol\gamma_{ab}=\tfrac12(\boldsymbol\gamma_a+\boldsymbol\gamma_b)$, and the targets $\Delta\mathbf P^{d,\mathrm{ref}}_{ab}$\;
Augment the pairs by the eight rotations and reflections of the square grid\;
Split the pairs of each problem into $80\%$ training and $20\%$ test pairs, keeping all symmetric copies of a pair on the same side, and initialize the network parameters $\theta$\;

\While{the number of epochs is not reached}{
    Sample a mini-batch $\mathcal B$ of training pairs\;
    \For{each pair $(a,b,d)\in\mathcal B$ and each node $s_q$}{
        Set $\uu_q=\uu_a+s_q(\uu_b-\uu_a)$ and $\mathbf f_q=\mathbf F_q/E_q$\;
        Evaluate $\mathcal N_\theta(\mathbf f_q,\boldsymbol\gamma_{ab})$ and form the unconstrained output $z_{\rm raw}$
        \graycomment{By Eqs.~\eqref{eq:analytic_spd_W}, \eqref{eq:Sxy_explicit}; $W_{\rm raw}\succ0$}\;
        Compute $\alpha_\star=\min\{1,1/\mu_W,1/\mu_G\}$ and $z_{\alpha_\star}=z_0+\alpha_\star(z_{\rm raw}-z_0)$
        \graycomment{By Proposition~\ref{prop:closed_form_ray}}\;
        Recover $A_d=S_{d,\alpha_\star}W_{\alpha_\star}^{-1}$ and take its closure rows $B_d(\uu_q)$\;
    }
    Predict $\widehat{\Delta\mathbf P}^{d}_{ab}=\sum_q\omega_q\,B_d(\uu_q)(\uu_b-\uu_a)$
    \graycomment{By Eq.~\eqref{eq:predicted_increment}}\;
    Compute the loss over $\mathcal B$ and update $\theta$ with AdamW, back-propagating through $\alpha_\star$
    \graycomment{By Eq.~\eqref{eq:multi_problem_loss}}\;
}
\Return $A_x(\cdot)$ and $A_y(\cdot)$\;
\end{algorithm}

This loss has three properties. First, it does not divide \ac{MC} data by $h$, so it does not amplify their statistical noise. Second, Eq.~\eqref{eq:predicted_increment} is the same straight-path integral, with the same quadrature, as the interface fluctuation of Section~\ref{sec:path_dg}. Training and discretization therefore use the same nonconservative product. Third, the features are frozen along each path. A pair $(a,b)$ uses the average $\boldsymbol\gamma_{ab}=\tfrac12(\boldsymbol\gamma_a+\boldsymbol\gamma_b)$ of the cell features at every quadrature node, which is also the feature used on the corresponding face in Section~\ref{sec:path_dg}. The cell features are computed from the reference moments by central differences in Eq.~\eqref{eq:gradient_features}. For a conservative closure, the path integral in Eq.~\eqref{eq:predicted_increment} equals $\mathbf P(\uu_b)-\mathbf P(\uu_a)$. The loss thus contains conservative closures as a special case.

A single closure is trained on reference data from several problems at once. Three preprocessing steps make the data of different problems comparable. First, the moments of each problem are divided by the largest energy density of that problem. The inputs $\mathbf f=\mathbf F/E$ and $\boldsymbol\gamma$ of Eq.~\eqref{eq:gradient_features} are both invariant under this rescaling. The rescaling brings the increments of all problems to the same order of magnitude. Second, we remove the cells whose energy density is below $10^{-6}$ times the largest value, together with the pairs that contain them. The flux factor in these cells is dominated by \ac{MC} noise. Third, we evaluate the loss of Eq.~\eqref{eq:increment_loss} per problem, each with its own variance $\sigma_{\Delta,m}^2$, and average the problem losses,
\begin{equation}
\mathcal L=\frac1{N_{\rm prob}}\sum_{m=1}^{N_{\rm prob}}\frac{1}{\sigma_{\Delta,m}^2}\,\frac{1}{|\mathcal E_m|}\sum_{(a,b,d)\in\mathcal E_m}\bigl\|\widehat{\Delta\mathbf P}^{d}_{ab}-\Delta\mathbf P^{d,\mathrm{ref}}_{ab}\bigr\|_2^2.
\label{eq:multi_problem_loss}
\end{equation}
This average keeps a problem with many cells from dominating a problem with few cells. The feature standardization uses the mean and standard deviation over the kept cells of all problems. We split the pairs of each problem into training and test pairs separately. Both sets thus contain every problem in the same proportion. Algorithm~\ref{alg:training} summarizes the procedure.

\subsection{Discontinuous Galerkin discretization}\label{sec:path_dg}

We discretize Eq.~\eqref{eq:quasilinear_m1} with a modal \ac{DG} method that treats the energy equation in conservation form and the two closed momentum equations with straight-path fluctuations~\cite{pares2006numerical,rhebergen2008discontinuous}. The closure enters the scheme only through $A_x(\uu)$ and $A_y(\uu)$, which are the certified matrices of Theorem~\ref{thm:hard_admissibility}.

Let $\Omega=\bigcup_{K\in\mathcal{T}_h}K$ be a rectangular mesh. For each element $K$, with reference map $x=x_K+\frac{h_x^K}{2}\xi$, $y=y_K+\frac{h_y^K}{2}\eta$, and $(\xi,\eta)\in[-1,1]^2$, we define $V_h^K=\mathrm{span}\{\psi_{ij}(\xi,\eta)=P_i(\xi)P_j(\eta):0\le i,j\le p\}$, where $P_i$ is the Legendre polynomial of degree $i$, and expand $\mathbf{u}_h|_K(\mathbf{x},t)=\sum_{i,j=0}^{p}\mathbf{u}_{ij}^K(t)\,\psi_{ij}(\xi,\eta)$. The one-dimensional Legendre mass matrix is $\mathbf M$ with entries $M_{ij}=\int_{-1}^1 P_i(\xi)P_j(\xi)\,d\xi=\frac{2}{2i+1}\delta_{ij}$. The element mass matrix $\mathbf M_K=\frac{h_x^Kh_y^K}{4}(\mathbf M\otimes\mathbf M)$ is therefore diagonal. Volume integrals use the tensor Gauss--Legendre rule with $\max(p+2,3)$ points per direction. Face integrals use the corresponding one-dimensional rule.

For a face $e$ of $K$ with outward unit normal $\nn_e$, we denote by $\uu^{\rm in}$ and $\uu^{\rm out}$ the traces from $K$ and from the neighboring element, respectively. On a vacuum boundary face, $\uu^{\rm out}$ is the zero state. The network evaluates $\mathbf F/E$ as $\mathbf F/\max(E,10^{-12})$ and therefore receives the input $\mathbf f=\mathbf 0$ at this state. A boundary face uses the features of its adjacent element, whose gradients are computed by one-sided differences.

The first row of $A(\uu;\nn)$ is the constant row $(0,n_x,n_y)$. The energy equation therefore has the exact flux $\mathbf F$. For every test function $v_h\in V_h^K$,
\begin{equation}
\int_K\partial_tE_h\,v_h\,d\mathbf x
-\int_K\mathbf F_h\cdot\nabla v_h\,d\mathbf x
+\sum_{e\subset\partial K}\int_e\widehat{F}_e\,v_h\,ds
=
\int_K(-\sigma_aE_h+Q)\,v_h\,d\mathbf x,
\label{eq:dg_energy}
\end{equation}
with the local Lax--Friedrichs flux
\begin{equation}
\widehat F_e=\frac12\,\nn_e\cdot\bigl(\mathbf F^{\rm in}+\mathbf F^{\rm out}\bigr)-\frac{\alpha_e}{2}\bigl(E^{\rm out}-E^{\rm in}\bigr).
\label{eq:dg_energy_flux}
\end{equation}
The flux $\widehat F_e$ is single-valued on every interior face. Summing Eq.~\eqref{eq:dg_energy} with $v_h=1$ over all elements therefore cancels the interior face contributions. The total energy changes only through the boundary fluxes and the source terms.

The closed rows have no flux. For the rows $k=1,2$ of Eq.~\eqref{eq:quasilinear_m1}, the scheme uses the strong volume term and interface fluctuations,
\begin{equation}
\begin{split}
&\int_K\partial_t(\uu_h)_k\,v_h\,d\mathbf x
+\int_K\bigl(A_x(\uu_h)\partial_x\uu_h+A_y(\uu_h)\partial_y\uu_h\bigr)_k\,v_h\,d\mathbf x\\
&\qquad+\sum_{e\subset\partial K}\int_e\bigl(\mathcal D_e\bigr)_k\,v_h\,ds
=-\int_K\sigma_t(\uu_h)_k\,v_h\,d\mathbf x,
\end{split}
\label{eq:dg_momentum}
\end{equation}
where
\begin{equation}
\mathcal D_e=\frac12\Bigl(\bar A_e-\alpha_eI\Bigr)\bigl(\uu^{\rm out}-\uu^{\rm in}\bigr),
\qquad
\bar A_e=\int_0^1A\bigl(\uu^{\rm in}+s(\uu^{\rm out}-\uu^{\rm in});\nn_e\bigr)\,ds.
\label{eq:dg_fluctuation}
\end{equation}
The path integral is evaluated with the same $N_q=4$ Gauss--Legendre nodes as in Eq.~\eqref{eq:predicted_increment}. The two fluctuations that the elements on either side of a face receive add up to $\bar A_e(\uu^{\rm out}-\uu^{\rm in})$, which is the path-consistency condition of~\cite{pares2006numerical}. For a conservative closure, $\bar A_e(\uu^{\rm out}-\uu^{\rm in})$ would equal the jump of the pressure flux. Equation~\eqref{eq:dg_momentum} would then reduce to a standard \ac{DG} scheme with a local Lax--Friedrichs flux. Applying Eq.~\eqref{eq:dg_fluctuation} to the energy row gives $\widehat F_e-\nn_e\cdot\mathbf F^{\rm in}$. The energy discretization in Eq.~\eqref{eq:dg_energy} is therefore the integrated-by-parts form of the same fluctuation, with the same dissipation coefficient $\alpha_e$.

By Theorem~\ref{thm:hard_admissibility}, every state on every path satisfies $\rho(A(\uu;\nn))\le1$ for every direction $\nn$. The value $1$ is therefore a uniform upper bound on the characteristic speeds on every face and for every face orientation, independently of the network output. In the computations, the dissipation coefficient $\alpha_e$ in Eq.~\eqref{eq:dg_fluctuation} is evaluated at sampled states,
\begin{equation}
\alpha_e=\max_{\uu\in\mathcal S_e}\ \rho\bigl(T(\uu;\nn_e)\bigr)\le1,
\qquad
T(\uu;\nn)=L^{-1}\bigl(n_xS_x+n_yS_y\bigr)L^{-\mathsf T},\quad W=LL^{\mathsf T},
\label{eq:dg_alpha}
\end{equation}
where $\mathcal S_e$ contains the two traces and the path quadrature states. This sampled value satisfies $\alpha_e\le\sup_{s\in[0,1]}\rho\bigl(A(\uu^{\rm in}+s(\uu^{\rm out}-\uu^{\rm in});\nn_e)\bigr)\le1$. The matrix $T(\uu;\nn)$ is symmetric and similar to $A(\uu;\nn)$. Its spectral radius is therefore the exact maximal speed and is computed with a symmetric eigenvalue solver. The averaged matrix $\bar A_e$ mixes states with different symmetrizers and need not be diagonalizable. The fluctuation in Eq.~\eqref{eq:dg_fluctuation} does not require diagonalizability.

The features $\boldsymbol\gamma_K$ of each element are computed from central differences of the element averages of the current iterate, as for the training data, and are held fixed within each Picard iteration. Volume quadrature points of $K$ use $\boldsymbol\gamma_K$. All states on the path of a face use the average of the features of the two adjacent elements. The certificate holds for every network input. The bound $\alpha_e\le1$ therefore also holds at states that leave the realizable set during the computation, and for every value of the frozen features.

\subsection{Steady-state Picard iteration}
The benchmark problems are steady. We therefore solve the steady form of Eqs.~\eqref{eq:dg_energy}--\eqref{eq:dg_momentum}, without the time derivatives, by a Picard iteration. At iteration $k$, we evaluate the closure at the current iterate $\uu_h^k$. The features $\boldsymbol\gamma_K$, the volume matrices $A_x,A_y$ at the quadrature points, and the face quantities $\bar A_e$ and $\alpha_e$ are computed and then held fixed. With these coefficients frozen, the steady residual is affine in $\uu_h$. We write it as $\mathcal L_h[\uu_h^k]\,\uu_h+\mathbf q_h$, where $\mathbf q_h$ contains the source $Q$. The sparse matrix of $\mathcal L_h$ is assembled exactly. Instead of solving $\mathcal L_h[\uu_h^k]\,\uu_h+\mathbf q_h=\mathbf 0$ directly, we take one implicit pseudo-time step of size $\Delta\tau$ toward the steady state, which damps the change of the iterate between two evaluations of the closure,
\begin{equation}
\Bigl(\mathcal L_h\bigl[\uu_h^{k}\bigr]-\frac{1}{\Delta\tau}\mathcal I\Bigr)\,\uu_h^{*}
=-\mathbf q_h-\frac{1}{\Delta\tau}\,\uu_h^{k},
\label{eq:picard_linear}
\end{equation}
which reduces to the plain Picard step as $\Delta\tau\to\infty$ and has the same fixed points for every $\Delta\tau$. The linear system is solved with a sparse direct solver. The iterate is then updated by
\begin{equation}
\uu_h^{k+1}=\Pi\bigl[(1-\omega)\uu_h^{k}+\omega\,\uu_h^{*}\bigr],
\label{eq:picard_update}
\end{equation}
where $\Pi$ enforces $E\ge10^{-10}$ and $|\mathbf F|\le0.999\,E$. We use $\Delta\tau=0.1$, $\omega=1$, and refresh the closure coefficients at every iteration. The projected iteration is terminated when the relative change $\|\uu_h^{k+1}-\uu_h^{k}\|/\|\uu_h^{k+1}\|$ falls below $10^{-6}$. The closure is evaluated anew at each iterate. Every linear system of the iteration therefore uses matrices that satisfy Theorem~\ref{thm:hard_admissibility}, with $\alpha_e\le1$. The frozen features of the analysis in Section~\ref{sec:problem} are exactly the features held fixed within one iteration. Algorithm~\ref{alg:dg} summarizes the solver.

\begin{algorithm}[!t]
\caption{DG computational procedure with Picard iteration}
\label{alg:dg}

\KwRequire{Mesh $\mathcal T_h$; materials $\sigma_a,\sigma_s$ and source $Q$; trained HN closure; pseudo-time step $\Delta\tau$; relaxation $\omega$; tolerance $\mathrm{tol}$.}
\KwEnsure{Final iterate $\uu_h$.}

Initialize $\uu_h^0$ with $(E,F_x,F_y)=(10^{-8},0,0)$ in every element\;
\For{$k=0,1,2,\dots$}{
    \textcolor{gray}{$\triangleright$ Freeze the closure at the current iterate}\;
    Compute the element features $\boldsymbol\gamma_K$ from central differences of the element averages of $\uu_h^k$
    \graycomment{By Eq.~\eqref{eq:gradient_features}}\;
    Evaluate $A_x,A_y$ at the volume quadrature points of every element with $\boldsymbol\gamma_K$\;
    Evaluate $A(\uu;\nn_e)$ at the traces and path nodes of every face with $\tfrac12(\boldsymbol\gamma_K+\boldsymbol\gamma_{K'})$\;
    Compute $\bar A_e$ and $\alpha_e\le1$
    \graycomment{By Eqs.~\eqref{eq:dg_fluctuation}, \eqref{eq:dg_alpha}}\;
    \textcolor{gray}{$\triangleright$ Linear steady problem with frozen coefficients}\;
    Assemble $\mathcal L_h[\uu_h^k]$: energy row by the conservative flux, momentum rows by the fluctuations
    \graycomment{By Eqs.~\eqref{eq:dg_energy_flux}, \eqref{eq:dg_fluctuation}}\;
    Solve $\bigl(\mathcal L_h[\uu_h^k]-\Delta\tau^{-1}\mathcal I\bigr)\uu_h^*=-\mathbf q_h-\Delta\tau^{-1}\uu_h^k$ with a sparse direct solver
    \graycomment{By Eq.~\eqref{eq:picard_linear}}\;
    \textcolor{gray}{$\triangleright$ Update and termination check}\;
    Set $\uu_h^{k+1}=\Pi\bigl[(1-\omega)\uu_h^k+\omega\,\uu_h^*\bigr]$
    \graycomment{By Eq.~\eqref{eq:picard_update}}\;
    \If{$\|\uu_h^{k+1}-\uu_h^k\|/\|\uu_h^{k+1}\|<\mathrm{tol}$}{\Return $\uu_h^{k+1}$\;}
}
\end{algorithm}

\begin{remark}[Discontinuous solutions]
For smooth solutions, Eq.~\eqref{eq:dg_momentum} is consistent with Eq.~\eqref{eq:quasilinear_m1} regardless of the path. For discontinuous solutions, the momentum jump conditions depend on the chosen path. Path-conservative schemes may converge to solutions with jump conditions that differ from those of the chosen path~\cite{castro2008many,abgrall2010comment}. The energy equation is discretized in conservation form and therefore remains conservative.
\end{remark}

\section{Numerical experiments}\label{sec:experiments}

In this section, we validate the proposed HN closure by steady \ac{DG} simulations of the closed $M_1$ system. The three experiments share the domain $\Omega=[0,7]^2$, vacuum boundaries, and isotropic sources of strength $Q=1$. They differ in the arrangement of materials and sources. Each experiment therefore probes a different transport regime:
\begin{itemize}
    \item Experiment~\ref{sec:ex1}: the lattice problem, in which a central source is surrounded by a checkerboard of absorbers in a scattering background;
    \item Experiment~\ref{sec:ex2}: the two-source problem, in which the fields of two disk sources overlap in a homogeneous absorbing medium;
    \item Experiment~\ref{sec:ex3}: the crooked-pipe problem, in which radiation travels through a bent scattering channel embedded in an absorbing wall.
\end{itemize}
In every experiment, the HN closure is compared with the Levermore closure in Eq.~\eqref{eq:Levermore} and with the Minerbo closure,
\begin{equation}
\chi_{\mathrm{Min}}(f)=\frac13+\frac{2f^2}{15}\bigl(3-f+3f^2\bigr).
\label{eq:Minerbo}
\end{equation}
The two analytical closures are solved by the same \ac{DG} method with the same mesh, polynomial degree, and Picard iteration, using the exact Jacobians of their fluxes in place of the learned matrices. The comparison thus isolates the effect of the closure.

The reference moments $(E,\mathbf F,\mathbf P)$ are computed by an analog \ac{MC} method with track-length estimators on a $70\times70$ grid, averaging independent runs with different seeds. All \ac{DG} solutions use the same $70\times70$ grid with piecewise constant elements ($p=0$) and Algorithm~\ref{alg:dg} with $\Delta\tau=0.1$, $\omega=1$, and $\mathrm{tol}=10^{-6}$. For the energy density, we report the relative errors
\begin{equation}
E_{E}:=\frac{\|E_h-E_{\mathrm{MC}}\|_{2,h}}{\|E_{\mathrm{MC}}\|_{2,h}},
\qquad
E_{\log E}:=\frac{\|\log_{10}E_h-\log_{10}E_{\mathrm{MC}}\|_{2,h}}{\|\log_{10}E_{\mathrm{MC}}\|_{2,h}},
\label{eq:error_metrics}
\end{equation}
with cell averages of both fields and $\|z\|_{2,h}^2=\sum_K|K|\,|z_K|^2$. The logarithmic error weighs the dark regions behind absorbers more strongly. Table~\ref{tab:exp_settings} lists the settings of the three experiments.

\begin{table}[!htbp]
\footnotesize
\renewcommand{\arraystretch}{1.12}
\setlength{\tabcolsep}{5pt}
\centering
\caption{Problem, \ac{MC} reference, and DG settings of the three experiments.}
\label{tab:exp_settings}
\begin{tabular}{llll}
\hline
 & Experiment~\ref{sec:ex1} & Experiment~\ref{sec:ex2} & Experiment~\ref{sec:ex3} \\
\hline
Problem & Lattice & Two sources & Crooked pipe \\
Domain & $[0,7]^2$ & $[0,7]^2$ & $[0,7]^2$ \\
Materials $(\sigma_a,\sigma_s)$ & \makecell[l]{absorbers $(10,0)$,\\ background $(0,1)$} & medium $(1,0)$ & \makecell[l]{wall $(10,0)$,\\ pipe $(0,1)$} \\
Source ($Q=1$) & $[3,4]^2$ & \makecell[l]{disks of radius $0.42$ at\\ $(2.1,2.8)$ and $(4.9,4.2)$} & $[1,2]\times[3,4]$ \\
Boundary condition & vacuum & vacuum & vacuum \\
\hline
\ac{MC} grid & $70\times70$ & $70\times70$ & $70\times70$ \\
Particles $N_p$ & $5\times10^8$ & $5\times10^8$ & $5\times10^8$ \\
\hline
DG mesh & $70\times70$ & $70\times70$ & $70\times70$ \\
Polynomial degree $p$ & $0$ & $0$ & $0$ \\
Picard iteration & \multicolumn{3}{l}{$\Delta\tau=0.1$, $\omega=1$, tolerance $10^{-6}$, closure refreshed every iteration} \\
Compared closures & \multicolumn{3}{l}{HN, Levermore, Minerbo} \\
\hline
\end{tabular}
\end{table}

\subsection{Training of the HN closure}
\label{sec:exp_training}

A single HN closure is trained for all three experiments. The training data consist of the \ac{MC} moments of the three problems in their reference material settings (Table~\ref{tab:exp_settings}). After removing the cells with $E<10^{-6}\max E$, the lattice, two-source, and crooked-pipe problems provide $9{,}660$, $9{,}660$, and $5{,}705$ pairs of neighboring cells, respectively. The grid and the closure structure are invariant under the symmetries of the square. We therefore augment the pairs by the eight rotations and reflections of the grid. Under these maps, the components of $\mathbf F$ and $\mathbf P$ are permuted and change sign accordingly. The features of Eq.~\eqref{eq:gradient_features} are recomputed from the transformed fields. All symmetric copies of a pair are assigned to the same side of the $80/20$ training and test split. As a result, no test pair has a transformed copy in the training set. The \ac{DG} simulations of Experiments~\ref{sec:ex1}--\ref{sec:ex3} also use material settings that are not included in the training data.

Regarding the network, Table~\ref{tab:hn_network} lists the architecture of Fig.~\ref{fig:dnn} and the optimization settings. Training minimizes Eq.~\eqref{eq:multi_problem_loss} by Algorithm~\ref{alg:training}. We use the final checkpoint in all three experiments.

\begin{table}[!htbp]
\footnotesize
\renewcommand{\arraystretch}{1.08}
\setlength{\tabcolsep}{4pt}
\centering
\caption{Neural network architecture and optimization settings of the HN closure, shared by all three numerical experiments.}
\label{tab:hn_network}
\begin{tabular}{lc}
\hline
 & HN network \\
\hline
Input dimension & $8$ \ ($\mathbf f$: $2$, $\boldsymbol\gamma$: $6$) \\
Output dimension & $14$ \ ($\widetilde E$: $6$, $r_1,\dots,r_4$: $4$, $J$: $3$, $\widehat\tau$: $1$) \\
Hidden layers & $[128]\times3$ \\
Activation & SiLU \\
Trainable parameters & $35{,}982$ \\
\hline
Constraint layer & $\rho=0.85$, \ reference point $a=\tfrac14$, \ $\varepsilon=10^{-4}$ \\
\hline
Optimizer & AdamW, batch size $2048$ \\
Training pairs & $160{,}160$ \ ($80\%$ of $3$ problems $\times$ $8$ symmetries) \\
Epochs & $75$ \ ($5{,}925$ iterations) \\
Learning rate & $10^{-3}$, cosine decay to $2\times10^{-5}$ \\
Path quadrature & $N_q=4$ Gauss--Legendre nodes \\
\hline
\end{tabular}
\end{table}

\begin{figure}[!htbp]
\centering
\includegraphics[width=0.6\linewidth]{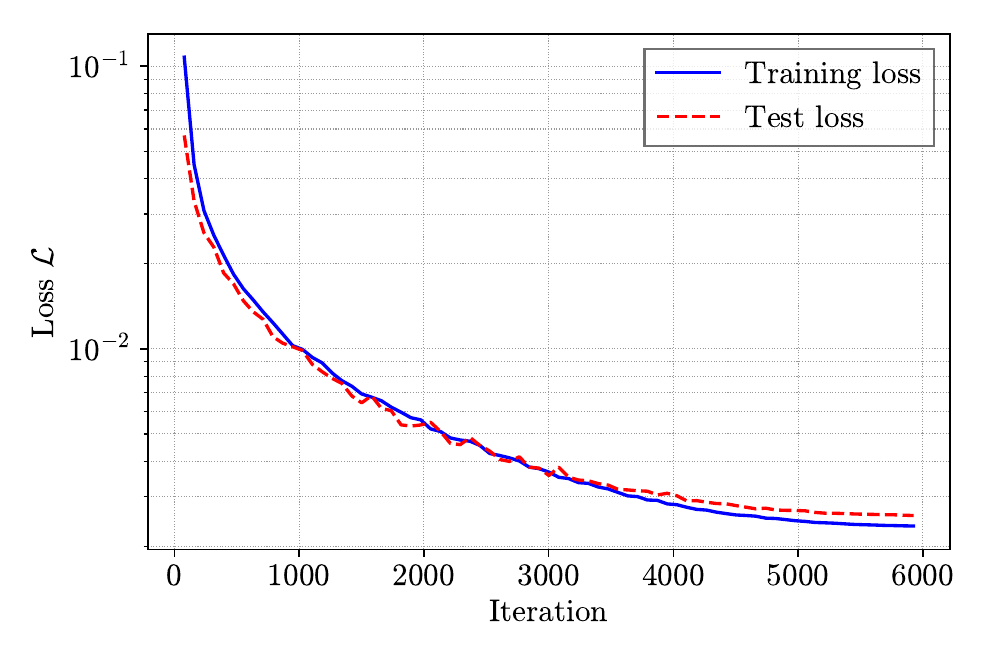}
\caption{Training history of the HN closure: the loss in Eq.~\eqref{eq:multi_problem_loss} on the training and test sets. One epoch corresponds to $79$ iterations with batch size $2048$.}
\label{fig:closure_loss_history}
\end{figure}

Figure~\ref{fig:closure_loss_history} shows the training history. The training and test losses decrease together and remain close throughout, with no sign of overfitting.

\begin{figure}[!htbp]
\centering
\includegraphics[width=\linewidth]{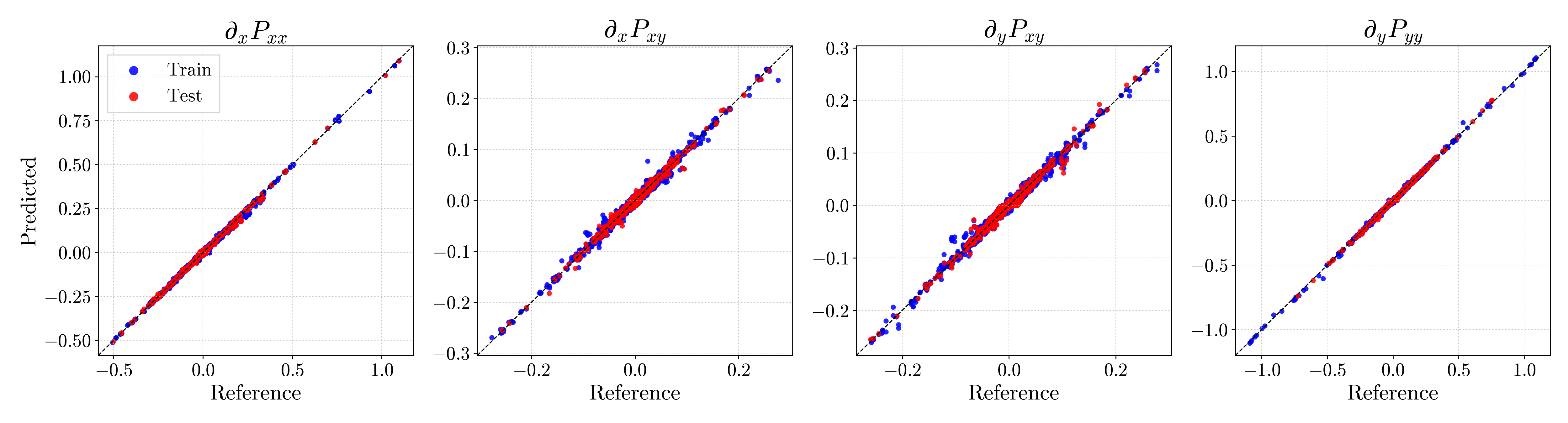}
\caption{Face derivatives of the pressure predicted by the HN closure versus the \ac{MC} reference, for the training (blue) and test (red) pairs of all three problems. The panels show $\partial_xP_{xx}$, $\partial_xP_{xy}$, $\partial_yP_{xy}$, and $\partial_yP_{yy}$. The dashed line indicates exact agreement.}
\label{fig:closure_actual_vs_predicted}
\end{figure}

Figure~\ref{fig:closure_actual_vs_predicted} compares the face derivatives predicted by the HN closure with the \ac{MC} reference for the pairs of all three problems. Table~\ref{tab:closure_accuracy} lists the relative errors together with those of the Levermore and Minerbo closures. For each pair of adjacent cells, the reference derivative is $(P_b-P_a)/h$. The predicted derivative is the path integral in Eq.~\eqref{eq:predicted_increment} divided by $h$. For an analytical closure, this path integral equals the difference of its pressures. All four components lie close to the diagonal. The training and test pairs are indistinguishable. On the test pairs, the relative error of the diagonal derivatives $\partial_xP_{xx}$ and $\partial_yP_{yy}$ is $5.2\%$ and $3.9\%$, about one sixth to one ninth of that of the analytical closures. The relative error of the mixed derivatives $\partial_xP_{xy}$ and $\partial_yP_{xy}$ is about $11\%$, compared with $26\%$ to $29\%$ for the Levermore and Minerbo closures. Thus, a single closure represents the pressure gradients of all three problems more accurately than both analytical closures, despite the hyperbolic form of its matrices in Section~\ref{sec:method}.

\begin{table}[!htbp]
\footnotesize
\renewcommand{\arraystretch}{1.12}
\setlength{\tabcolsep}{5pt}
\centering
\caption{Relative $L^2$ errors of the face derivatives of the pressure over the pairs of all three problems. The HN closure is evaluated on its training and test pairs, and the analytical closures on all pairs.}
\label{tab:closure_accuracy}
\begin{tabular}{lcccc}
\hline
Closure & $\partial_xP_{xx}$ & $\partial_xP_{xy}$ & $\partial_yP_{xy}$ & $\partial_yP_{yy}$ \\
\hline
HN (training pairs) & $0.050$ & $0.103$ & $0.108$ & $0.034$ \\
HN (test pairs) & $0.052$ & $0.105$ & $0.112$ & $0.039$ \\
Levermore & $0.333$ & $0.273$ & $0.263$ & $0.342$ \\
Minerbo & $0.319$ & $0.273$ & $0.285$ & $0.320$ \\
\hline
\end{tabular}
\end{table}

On all \ac{MC} states of the three problems, every eigenvalue of $A(\uu;\nn)$ is real. The largest characteristic speed over $720$ uniformly spaced directions is $0.9996$. The smallest eigenvalue of $\Gmat$ over all states equals the margin $\varepsilon=10^{-4}$. The constraint layer is active ($\alpha_\star<1$) at $54\%$ of the states, with the smallest step $\alpha_\star=0.36$. Without this layer, the network output would leave the admissible set at more than half of these states.

\subsection{Experiment 1: Lattice problem}
\label{sec:ex1}

We first test the closure on the lattice problem, a standard benchmark for $M_1$ closures in which radiation from a central source must pass between optically thick absorbers. In this problem, the unit source cell $[3,4]^2$ is surrounded by a checkerboard of purely absorbing unit cells with $(\sigma_a,\sigma_s)=(10,0)$ in a purely scattering background with $(\sigma_a,\sigma_s)=(0,1)$. Besides this training setting, we solve four settings that were not used for training: weaker absorbers, $\sigma_a^{\rm obs}\in\{5,2\}$, a stronger absorber, $\sigma_a^{\rm obs}=15$, and a stronger background scattering, $\sigma_s^{\rm bg}=5$. Their \ac{MC} references use $N_p=2\times10^8$ particles.

\begin{figure}[!htbp]
\centering
\includegraphics[width=0.78\linewidth]{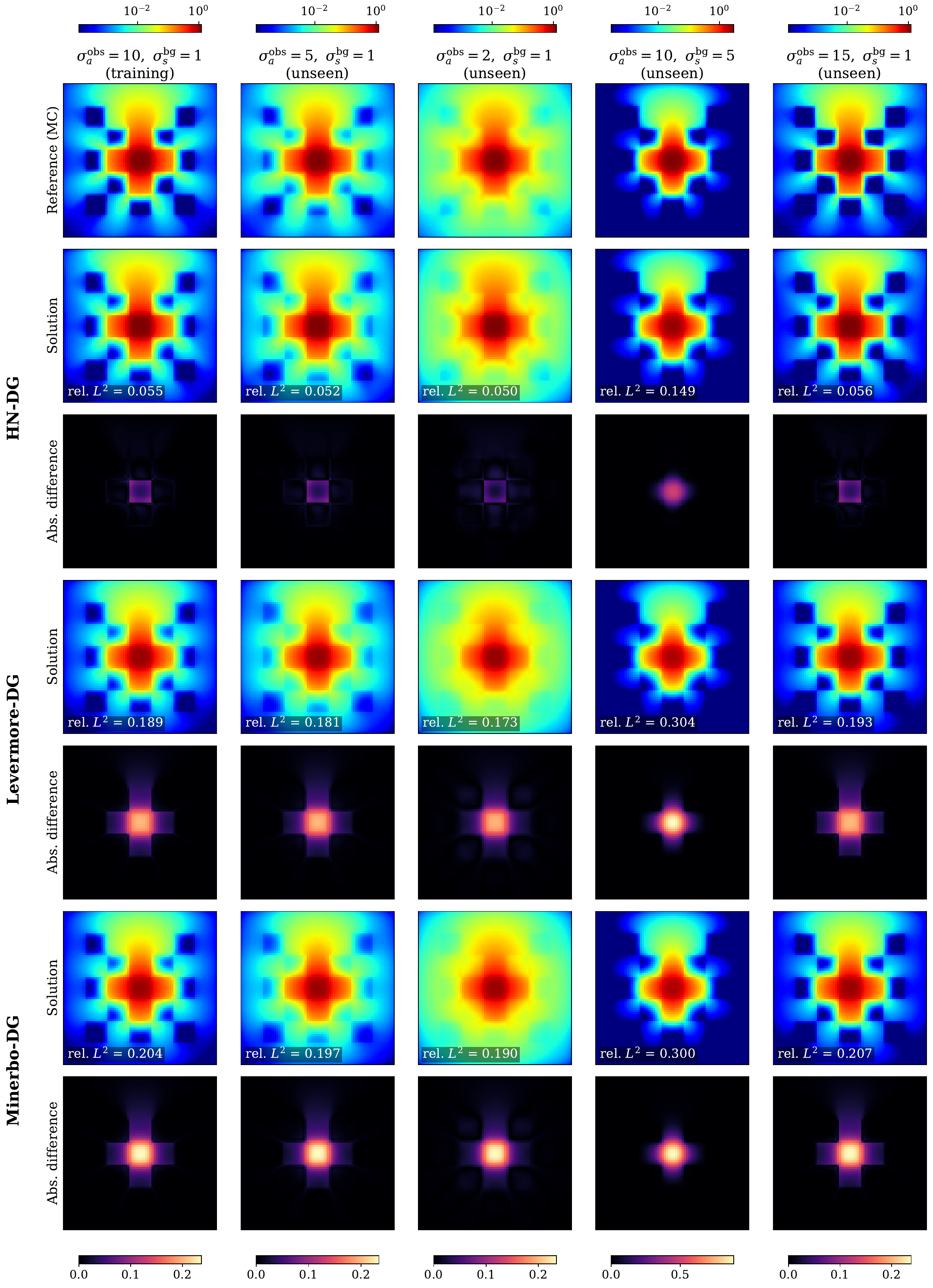}
\caption{Energy density of the lattice problem in Experiment~\ref{sec:ex1} for five material settings. The first row shows the \ac{MC} reference. Each method then occupies two rows, its solution and the absolute difference from the reference, for the proposed HN-DG and the Levermore-DG and Minerbo-DG closures. In each column, the solutions use the logarithmic color range of the reference. The absolute differences use a common linear scale. The first column is the training setting. The other columns were not used for training.}
\label{fig:lattice_solutions}
\end{figure}

Figure~\ref{fig:lattice_solutions} compares the energy densities. Table~\ref{tab:ex1_errors} lists the errors. In all five settings, the HN closure gives the smallest errors $E_E$ and $E_{\log E}$. In the training setting, $E_E$ is $5.5\%$ for HN-DG, compared with $18.9\%$ for Levermore-DG and $20.4\%$ for Minerbo-DG. The analytical closures underestimate the energy density in and around the source cell. The HN error in this region is much smaller. For the weaker and stronger absorbers, the HN error also stays between $5.0\%$ and $5.6\%$. For $\sigma_s^{\rm bg}=5$, all errors increase. The HN error of $14.9\%$, however, is still about half of that of the analytical closures.

\begin{figure}[!htbp]
\centering
\includegraphics[width=0.62\linewidth]{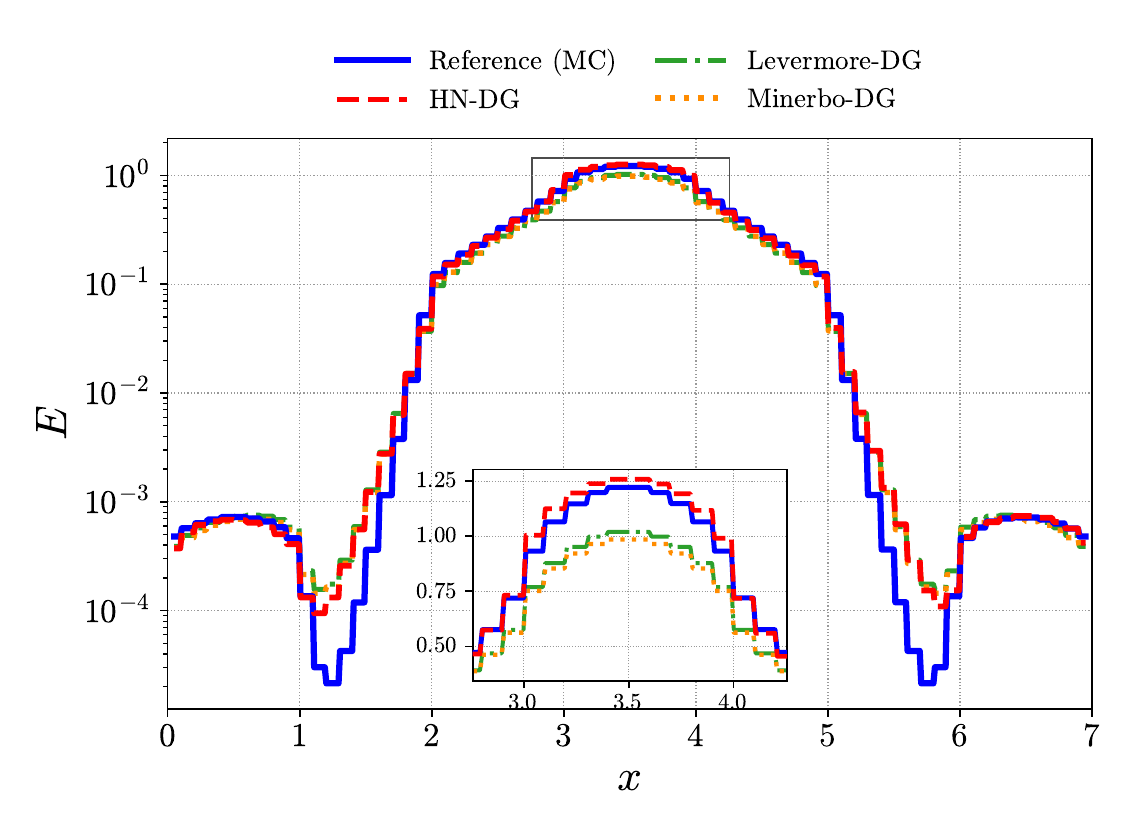}
\caption{Lattice problem in Experiment~\ref{sec:ex1}, training setting: energy density at $y=3.55$ for the \ac{MC} reference and the three closures. The inset enlarges the peak.}
\label{fig:lattice_slice}
\end{figure}

The differences in the logarithmic error are smaller. This error is dominated by the dark cells behind the absorbers. All closures overestimate the small energy density there by a similar factor. The slice in Fig.~\ref{fig:lattice_slice} shows the same behavior. The three closures agree in the absorbers. The inset shows that the HN solution follows the peak of the reference in the source cell. Both analytical closures underestimate this peak.

\begin{figure}[!htbp]
\centering
\includegraphics[width=0.62\linewidth]{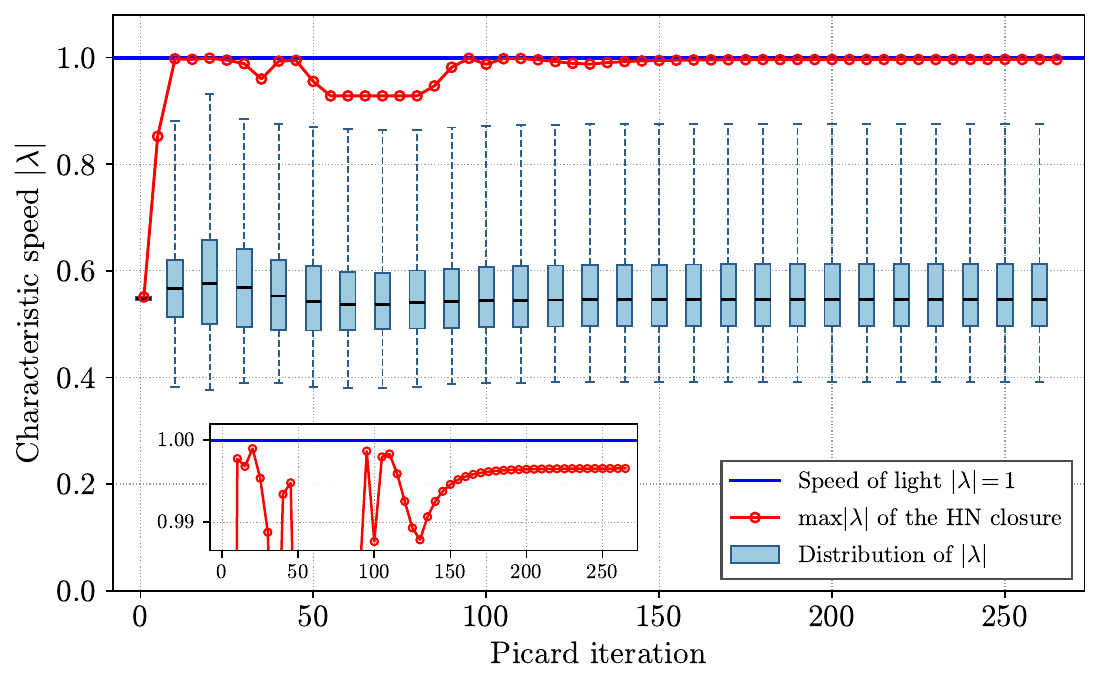}
\caption{Lattice problem in Experiment~\ref{sec:ex1}, training setting: characteristic speeds of the HN closure at all states evaluated by the solver (volume quadrature points and face path nodes), recorded every five iterations of Algorithm~\ref{alg:dg}. Box plots show the distribution every ten iterations (box: 25--75\%, line: median, whiskers: 1--99\%). The red line with markers connects the largest speed of each recorded iteration. The blue line marks the speed of light $|\lambda|=1$. The inset enlarges the region near the bound.}
\label{fig:lattice_speed}
\end{figure}

Figure~\ref{fig:lattice_speed} shows the characteristic speeds of the HN closure during the Picard iteration. The intermediate iterates are not in the training data. The first iterates are far from any steady solution. Nevertheless, all speeds remain below one at every recorded iteration, with a largest value of $0.9990$. The Picard iteration terminates after $269$ iterations, compared with $189$ for Levermore-DG.

\begin{table}[!htbp]
\footnotesize
\centering
\setlength{\tabcolsep}{3pt}
\caption{Errors in Eq.~\eqref{eq:error_metrics} for the lattice problem in Experiment~\ref{sec:ex1}. The first column is the training setting. The smallest error in each column is shown in bold.}
\label{tab:ex1_errors}
\begin{tabular}{llccccc}
\hline
 & & \multicolumn{5}{c}{$(\sigma_a^{\rm obs},\sigma_s^{\rm bg})$} \\
Method & Error & $(10,1)$ & $(5,1)$ & $(2,1)$ & $(10,5)$ & $(15,1)$ \\
\hline
\multirow{2}{*}{HN-DG} & $E_E$ & $\mathbf{5.53\times10^{-2}}$ & $\mathbf{5.23\times10^{-2}}$ & $\mathbf{4.99\times10^{-2}}$ & $\mathbf{1.49\times10^{-1}}$ & $\mathbf{5.63\times10^{-2}}$ \\
 & $E_{\log E}$ & $\mathbf{7.60\times10^{-2}}$ & $\mathbf{4.65\times10^{-2}}$ & $\mathbf{3.39\times10^{-2}}$ & $\mathbf{6.46\times10^{-2}}$ & $\mathbf{1.10\times10^{-1}}$ \\
\hline
\multirow{2}{*}{Levermore-DG} & $E_E$ & $1.89\times10^{-1}$ & $1.81\times10^{-1}$ & $1.73\times10^{-1}$ & $3.04\times10^{-1}$ & $1.93\times10^{-1}$ \\
 & $E_{\log E}$ & $1.04\times10^{-1}$ & $7.88\times10^{-2}$ & $5.95\times10^{-2}$ & $6.93\times10^{-2}$ & $1.32\times10^{-1}$ \\
\hline
\multirow{2}{*}{Minerbo-DG} & $E_E$ & $2.04\times10^{-1}$ & $1.97\times10^{-1}$ & $1.90\times10^{-1}$ & $3.00\times10^{-1}$ & $2.07\times10^{-1}$ \\
 & $E_{\log E}$ & $1.04\times10^{-1}$ & $7.86\times10^{-2}$ & $5.63\times10^{-2}$ & $6.58\times10^{-2}$ & $1.32\times10^{-1}$ \\
\hline
\end{tabular}
\end{table}

\subsection{Experiment 2: Two-source problem}
\label{sec:ex2}

The second experiment contains no obstacle. Two disk sources of radius $0.42$, centered at $(2.1,2.8)$ and $(4.9,4.2)$, emit isotropically in a homogeneous absorbing medium with $(\sigma_a,\sigma_s)=(1,0)$. By symmetry, the flux vanishes at the midpoint $(3.5,3.5)$ between the sources. The reference gives $|\mathbf F|/E<10^{-4}$ there. The radiation at this point, however, arrives mainly along the line joining the two sources. The pressure tensor is thus strongly anisotropic, with $P_{xy}/E=0.29$, $P_{xx}/E=0.60$, and $P_{yy}/E=0.16$ in the reference. The Levermore and Minerbo closures depend only on $\mathbf F/E$ and therefore predict the isotropic pressure $P_{xx}/E=P_{yy}/E=\tfrac13$ and $P_{xy}=0$ at this point. In contrast, the HN closure also receives the gradient features, which do not vanish at this point. As unseen settings, we use a stronger absorption, $\sigma_a=2$, and scattering media with $(\sigma_a,\sigma_s)\in\{(1,1),(3,1),(5,1)\}$.

\begin{figure}[!htbp]
\centering
\includegraphics[width=0.78\linewidth]{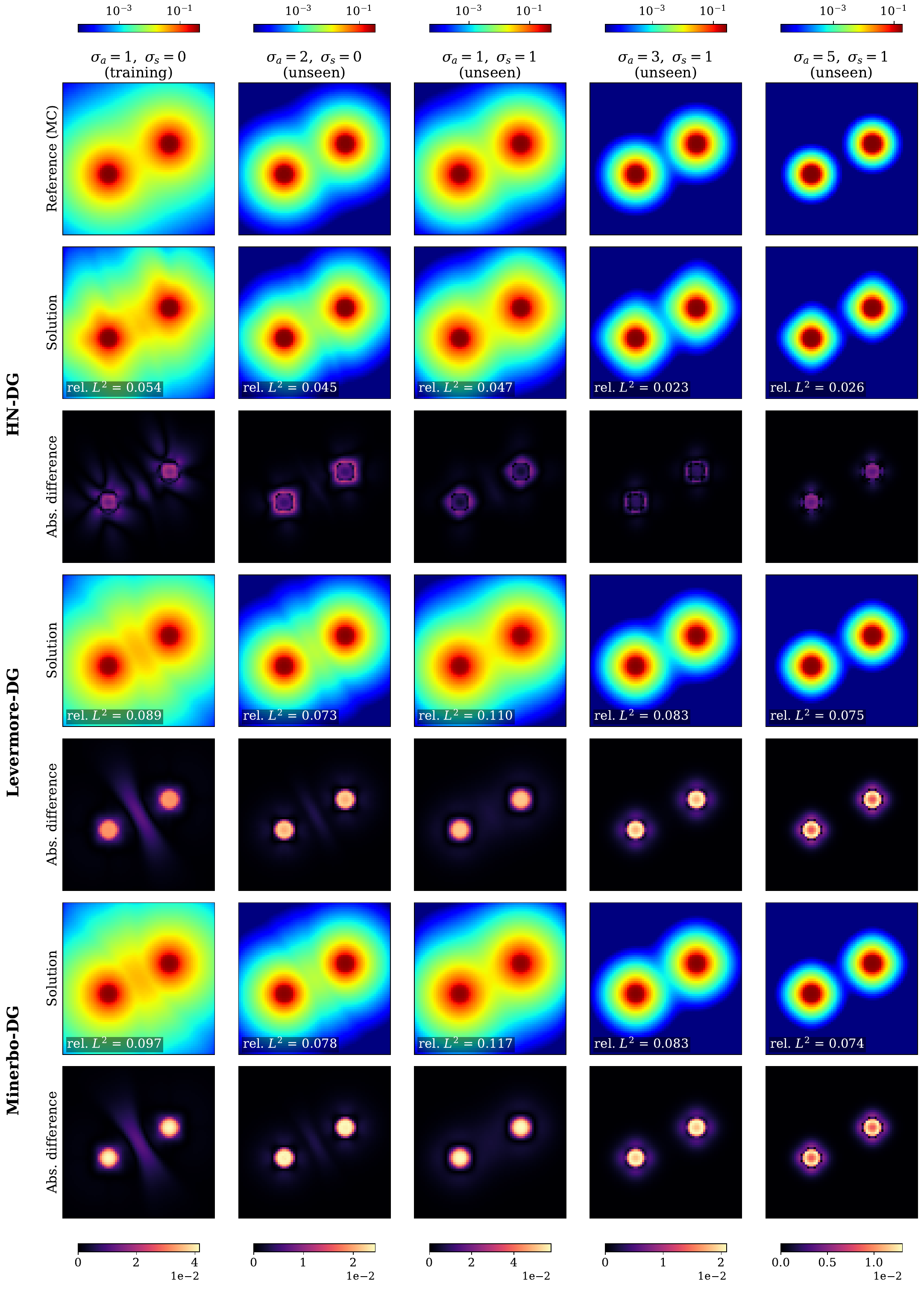}
\caption{Energy density of the two-source problem in Experiment~\ref{sec:ex2} for five material settings. The first row shows the \ac{MC} reference. Each method then occupies two rows, its solution and the absolute difference from the reference, for the proposed HN-DG and the Levermore-DG and Minerbo-DG closures. In each column, the solutions use the logarithmic color range of the reference. The absolute differences use a common linear scale. The first column is the training setting. The other columns were not used for training.}
\label{fig:two_sources_solutions}
\end{figure}

Figure~\ref{fig:two_sources_solutions} and Table~\ref{tab:ex2_errors} show the results. In the training setting, $E_E$ is $5.4\%$ for HN-DG, compared with $8.9\%$ for Levermore-DG and $9.7\%$ for Minerbo-DG. The analytical closures underestimate the energy density inside the sources by about $8\%$. The HN closure is within $3\%$ there. In all four unseen settings, the HN closure is again the most accurate in both error measures, with $E_E$ between $2.3\%$ and $4.7\%$, compared with $7.4\%$ to $11.7\%$ for the analytical closures. The advantage is largest in the optically thicker media, $(\sigma_a,\sigma_s)=(3,1)$ and $(5,1)$, where the HN error is about one third of that of the analytical closures.

\begin{figure}[!htbp]
\centering
\includegraphics[width=0.62\linewidth]{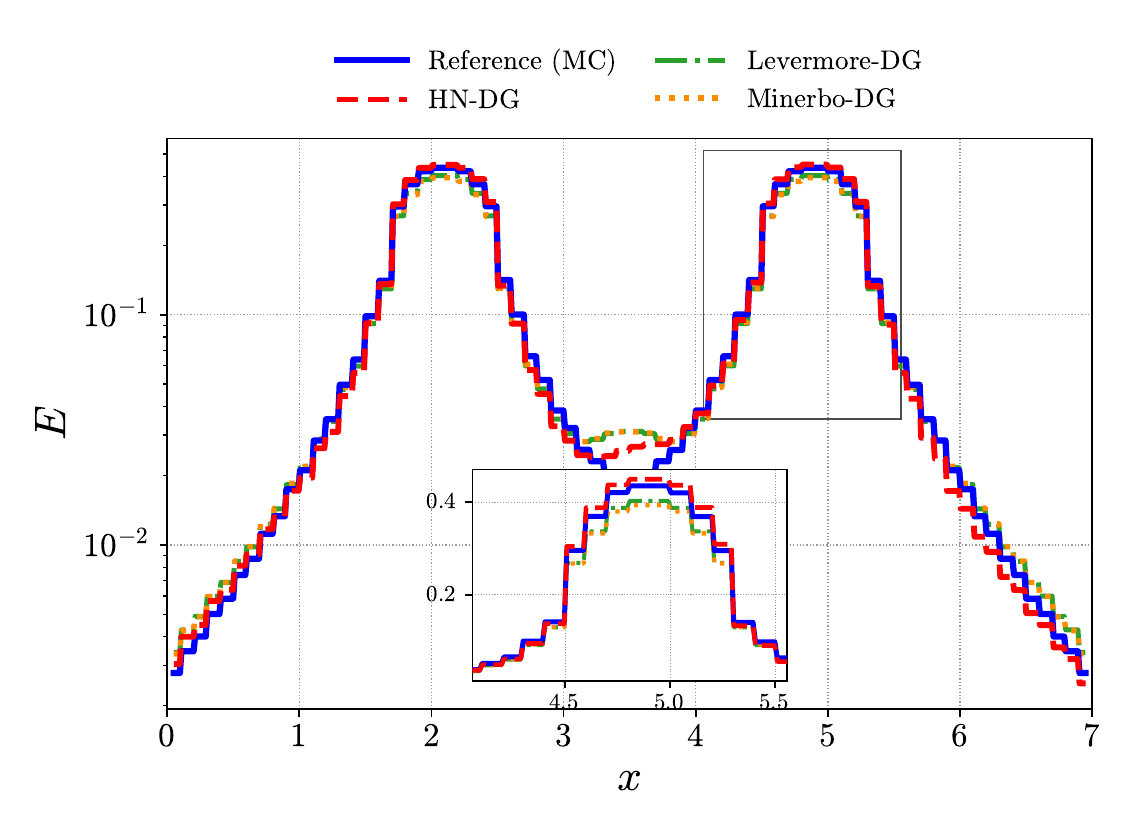}
\caption{Two-source problem in Experiment~\ref{sec:ex2}, training setting: energy density on the line through both sources for the \ac{MC} reference and the three closures. The inset enlarges the peak.}
\label{fig:two_sources_slice}
\end{figure}

The slice along the line through both sources in Fig.~\ref{fig:two_sources_slice} shows that all closures overestimate the minimum of the energy density between the sources, by $36\%$ for HN-DG and by $57\%$ to $58\%$ for the analytical closures. The inset shows that the HN solution matches the peak of the source. The analytical closures underestimate this peak.

\begin{figure}[!htbp]
\centering
\includegraphics[width=0.62\linewidth]{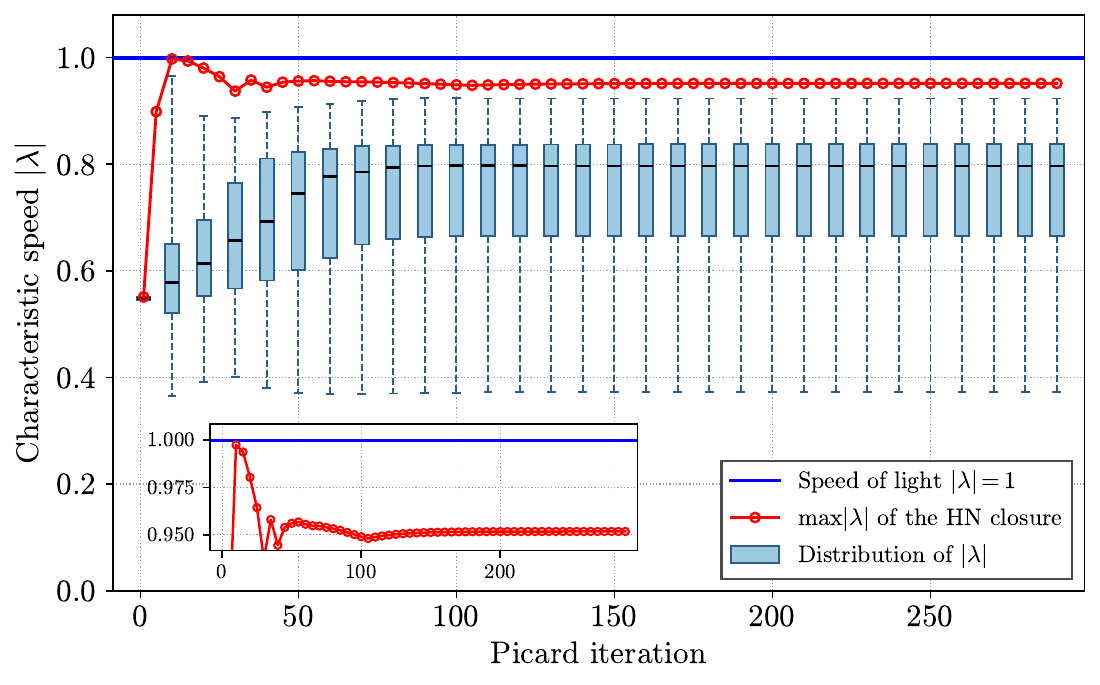}
\caption{Two-source problem in Experiment~\ref{sec:ex2}, training setting: characteristic speeds of the HN closure at all states evaluated by the solver (volume quadrature points and face path nodes), recorded every five iterations of Algorithm~\ref{alg:dg}. Box plots show the distribution every ten iterations (box: 25--75\%, line: median, whiskers: 1--99\%). The red line with markers connects the largest speed of each recorded iteration. The blue line marks the speed of light $|\lambda|=1$. The inset enlarges the region near the bound.}
\label{fig:two_sources_speed}
\end{figure}

The characteristic speeds in Fig.~\ref{fig:two_sources_speed} remain below one at every recorded iteration, with a largest value of $0.9976$.

\begin{table}[!htbp]
\footnotesize
\centering
\setlength{\tabcolsep}{3pt}
\caption{Errors in Eq.~\eqref{eq:error_metrics} for the two-source problem in Experiment~\ref{sec:ex2}. The first column is the training setting. The smallest error in each column is shown in bold.}
\label{tab:ex2_errors}
\begin{tabular}{llccccc}
\hline
 & & \multicolumn{5}{c}{$(\sigma_a,\sigma_s)$} \\
Method & Error & $(1,0)$ & $(2,0)$ & $(1,1)$ & $(3,1)$ & $(5,1)$ \\
\hline
\multirow{2}{*}{HN-DG} & $E_E$ & $\mathbf{5.37\times10^{-2}}$ & $\mathbf{4.48\times10^{-2}}$ & $\mathbf{4.67\times10^{-2}}$ & $\mathbf{2.27\times10^{-2}}$ & $\mathbf{2.65\times10^{-2}}$ \\
 & $E_{\log E}$ & $\mathbf{3.78\times10^{-2}}$ & $\mathbf{4.18\times10^{-2}}$ & $\mathbf{2.83\times10^{-2}}$ & $\mathbf{5.96\times10^{-2}}$ & $\mathbf{1.16\times10^{-1}}$ \\
\hline
\multirow{2}{*}{Levermore-DG} & $E_E$ & $8.88\times10^{-2}$ & $7.35\times10^{-2}$ & $1.10\times10^{-1}$ & $8.27\times10^{-2}$ & $7.47\times10^{-2}$ \\
 & $E_{\log E}$ & $6.48\times10^{-2}$ & $8.00\times10^{-2}$ & $5.27\times10^{-2}$ & $9.40\times10^{-2}$ & $1.41\times10^{-1}$ \\
\hline
\multirow{2}{*}{Minerbo-DG} & $E_E$ & $9.73\times10^{-2}$ & $7.82\times10^{-2}$ & $1.17\times10^{-1}$ & $8.35\times10^{-2}$ & $7.36\times10^{-2}$ \\
 & $E_{\log E}$ & $6.18\times10^{-2}$ & $7.49\times10^{-2}$ & $4.65\times10^{-2}$ & $7.97\times10^{-2}$ & $1.29\times10^{-1}$ \\
\hline
\end{tabular}
\end{table}

\subsection{Experiment 3: Crooked-pipe problem}
\label{sec:ex3}

The third experiment is the crooked-pipe problem. Radiation emitted by the source block $[1,2]\times[3,4]$ travels through a bent scattering pipe with $(\sigma_a,\sigma_s)=(0,1)$ embedded in an absorbing wall with $(\sigma_a,\sigma_s)=(10,0)$. The pipe splits into two branches that rejoin downstream. Strong gradients across the pipe walls and the turns of the channel make this problem a test of streaming along a curved path. As in Experiment~\ref{sec:ex1}, we also solve four unseen settings: weaker walls, $\sigma_a^{\rm wall}\in\{5,2\}$, a stronger pipe scattering, $\sigma_s^{\rm pipe}=5$, and the combination $(\sigma_a^{\rm wall},\sigma_s^{\rm pipe})=(5,4)$.

\begin{figure}[!htbp]
\centering
\includegraphics[width=0.78\linewidth]{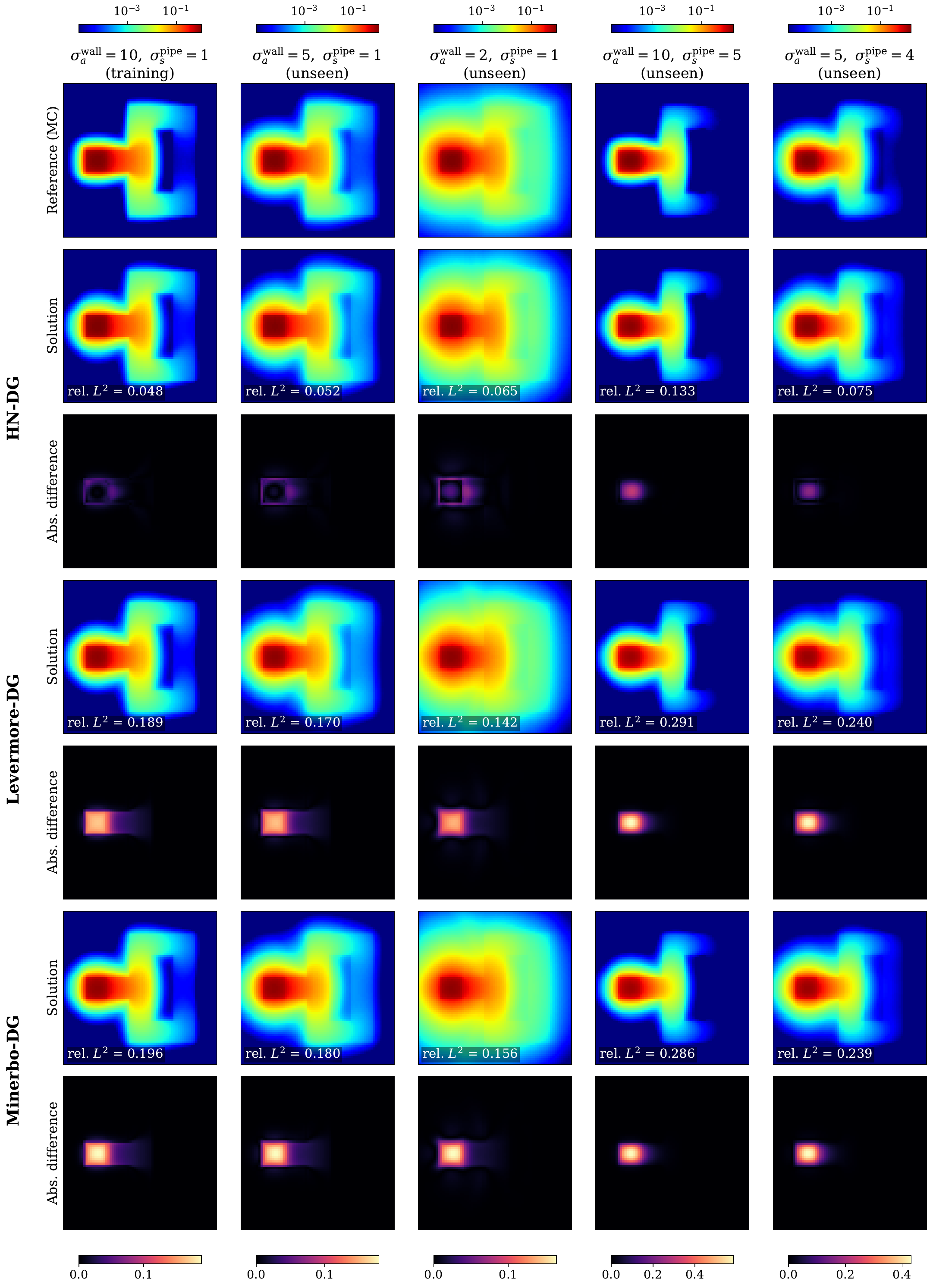}
\caption{Energy density of the crooked-pipe problem in Experiment~\ref{sec:ex3} for five material settings. The first row shows the \ac{MC} reference. Each method then occupies two rows, its solution and the absolute difference from the reference, for the proposed HN-DG and the Levermore-DG and Minerbo-DG closures. In each column, the solutions use the logarithmic color range of the reference. The absolute differences use a common linear scale. The first column is the training setting. The other columns were not used for training.}
\label{fig:crooked_pipe_solutions}
\end{figure}

Figure~\ref{fig:crooked_pipe_solutions} and Table~\ref{tab:ex3_errors} show the results. The HN closure again gives the smallest error $E_E$ and the smallest logarithmic error in all five settings. In the training setting, $E_E$ is $4.8\%$ for HN-DG, compared with $18.9\%$ for Levermore-DG and $19.6\%$ for Minerbo-DG. The largest errors of the analytical closures occur in the source block and the first segment of the pipe. There, they underestimate the energy density. For $\sigma_a^{\rm wall}=2$, radiation penetrates the wall. The solution therefore differs considerably from the training setting. The HN error remains $6.5\%$ in this case. For $\sigma_s^{\rm pipe}=5$, the HN error increases to $13.3\%$, which is still less than half of the $29\%$ of the analytical closures. For $(5,4)$, the HN error is $7.5\%$, compared with $24\%$.

\begin{figure}[!htbp]
\centering
\includegraphics[width=0.62\linewidth]{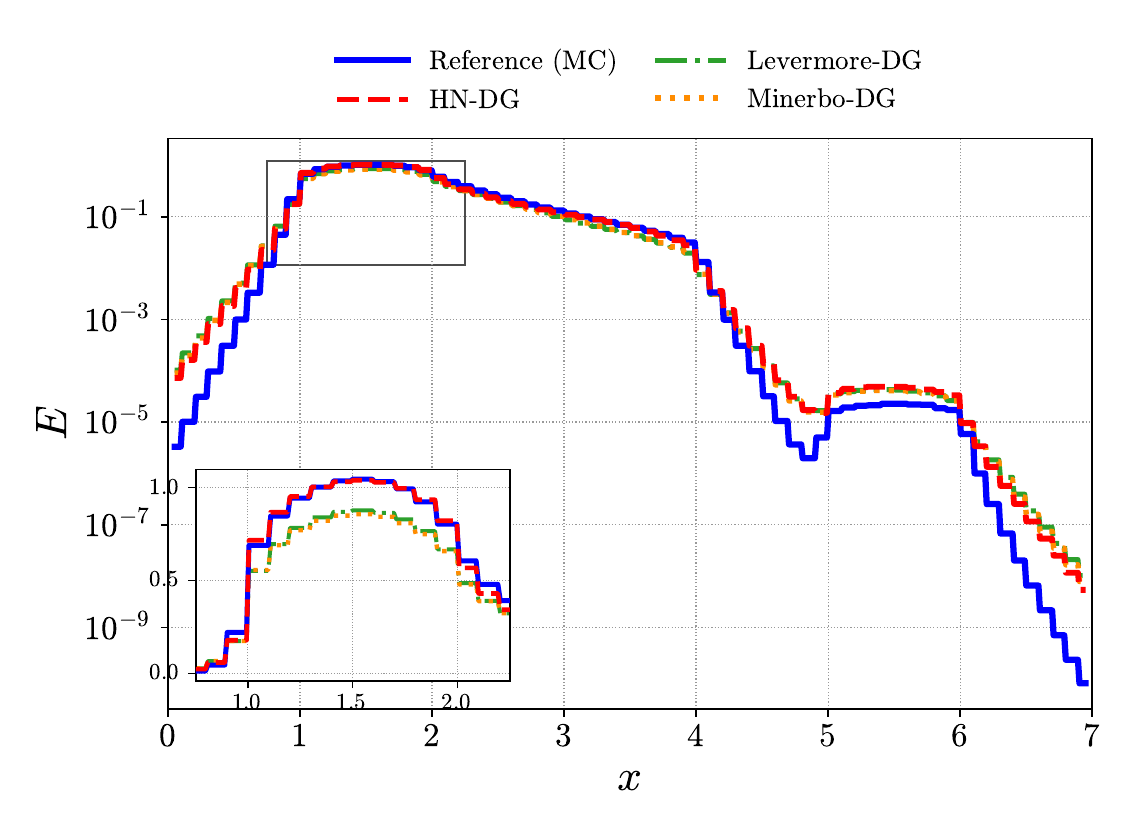}
\caption{Crooked-pipe problem in Experiment~\ref{sec:ex3}, training setting: energy density at $y=3.55$ for the \ac{MC} reference and the three closures. The inset enlarges the peak.}
\label{fig:crooked_pipe_slice}
\end{figure}

The slice in Fig.~\ref{fig:crooked_pipe_slice} passes through the source and the two branches of the pipe. The HN solution follows the reference along the pipe and matches the peak in the source block (inset). All closures overestimate the energy density inside the wall.

\begin{figure}[!htbp]
\centering
\includegraphics[width=0.62\linewidth]{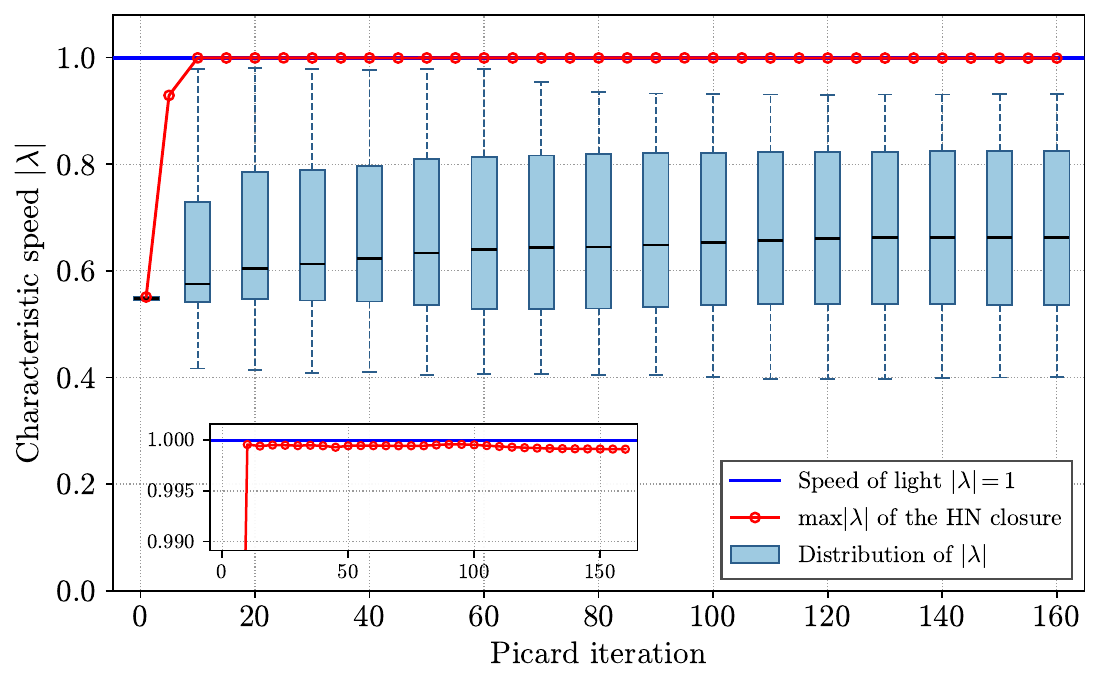}
\caption{Crooked-pipe problem in Experiment~\ref{sec:ex3}, training setting: characteristic speeds of the HN closure at all states evaluated by the solver (volume quadrature points and face path nodes), recorded every five iterations of Algorithm~\ref{alg:dg}. Box plots show the distribution every ten iterations (box: 25--75\%, line: median, whiskers: 1--99\%). The red line with markers connects the largest speed of each recorded iteration. The blue line marks the speed of light $|\lambda|=1$. The inset enlarges the region near the bound.}
\label{fig:crooked_pipe_speed}
\end{figure}

The characteristic speeds in Fig.~\ref{fig:crooked_pipe_speed} stay below one throughout the iteration, with a largest value of $0.9996$. The Picard iteration terminates after $160$ iterations, compared with $127$ for Levermore-DG.

\begin{table}[!htbp]
\footnotesize
\centering
\setlength{\tabcolsep}{3pt}
\caption{Errors in Eq.~\eqref{eq:error_metrics} for the crooked-pipe problem in Experiment~\ref{sec:ex3}. The first column is the training setting. The smallest error in each column is shown in bold.}
\label{tab:ex3_errors}
\begin{tabular}{llccccc}
\hline
 & & \multicolumn{5}{c}{$(\sigma_a^{\rm wall},\sigma_s^{\rm pipe})$} \\
Method & Error & $(10,1)$ & $(5,1)$ & $(2,1)$ & $(10,5)$ & $(5,4)$ \\
\hline
\multirow{2}{*}{HN-DG} & $E_E$ & $\mathbf{4.84\times10^{-2}}$ & $\mathbf{5.18\times10^{-2}}$ & $\mathbf{6.46\times10^{-2}}$ & $\mathbf{1.33\times10^{-1}}$ & $\mathbf{7.46\times10^{-2}}$ \\
 & $E_{\log E}$ & $\mathbf{1.77\times10^{-1}}$ & $\mathbf{9.83\times10^{-2}}$ & $\mathbf{4.87\times10^{-2}}$ & $\mathbf{1.66\times10^{-1}}$ & $\mathbf{9.40\times10^{-2}}$ \\
\hline
\multirow{2}{*}{Levermore-DG} & $E_E$ & $1.89\times10^{-1}$ & $1.70\times10^{-1}$ & $1.42\times10^{-1}$ & $2.91\times10^{-1}$ & $2.40\times10^{-1}$ \\
 & $E_{\log E}$ & $1.93\times10^{-1}$ & $1.20\times10^{-1}$ & $6.21\times10^{-2}$ & $1.73\times10^{-1}$ & $1.07\times10^{-1}$ \\
\hline
\multirow{2}{*}{Minerbo-DG} & $E_E$ & $1.96\times10^{-1}$ & $1.80\times10^{-1}$ & $1.56\times10^{-1}$ & $2.86\times10^{-1}$ & $2.39\times10^{-1}$ \\
 & $E_{\log E}$ & $1.87\times10^{-1}$ & $1.13\times10^{-1}$ & $5.71\times10^{-2}$ & $1.67\times10^{-1}$ & $9.89\times10^{-2}$ \\
\hline
\end{tabular}
\end{table}

\FloatBarrier
\section{Conclusion}\label{sec:conclusion}
We have presented an \ac{ML} closure for moment systems that guarantees hyperbolicity and the speed-of-light bound in every direction. The network predicts the coefficient matrices of the quasilinear system through a common symmetric positive definite inverse symmetrizer. The construction keeps the transport rows exact and uses a single mixed-pressure coefficient. The symmetrizer makes every directional matrix similar to a symmetric matrix. We showed that the speed-of-light bound in all directions is equivalent to a family of matrix inequalities indexed by the direction. In two spatial dimensions, the matrix Fej\'er--Riesz theorem reduces this family to a single LMI with a skew-symmetric auxiliary matrix. The construction applies to moment systems with any number of moments. A constraint layer maps every network output into the resulting convex set by a closed-form step toward a strictly feasible reference point, with one symmetric eigenvalue computation per matrix inequality. The closure models the pressure gradient. The constrained matrices are therefore exactly the coefficient matrices of the partially conservative \ac{DG} scheme. The guarantee provides a uniform upper bound on the characteristic speeds in this scheme, independently of the network output.

In the numerical experiments on the $M_1$ system, a single closure was trained on the lattice, two-source, and crooked-pipe problems. Its characteristic speeds stayed below the speed of light at every recorded iteration, including intermediate iterates far from the training data. In the training settings, the relative error of the steady energy density was about $5\%$ for all three problems, compared with $9\%$ to $20\%$ for the Levermore and Minerbo closures. The HN closure was the most accurate of the three closures in all fifteen material settings, twelve of which were not used for training.

The guarantees refer to the frozen-feature system, in which the gradient features are held fixed during the evaluation of the coefficient matrices. The analysis does not cover the convergence of the iteration that updates the features. In addition, the nonconservative momentum equations make the jump conditions of discontinuous solutions depend on the chosen path. Future work includes the application to higher-order moment systems, an LMI certificate for three spatial dimensions, where the one-variable Fej\'er--Riesz theorem no longer applies, and time-dependent and frequency-dependent radiative transfer.


\section*{Acknowledgments}
We gratefully acknowledge the support from DARPA MATHBAC program under grant number: HR0011-26-3-E152, the National Science Foundation (DMS-2533878, DMS-2053746, DMS-2134209, ECCS-2328241, CBET-2347401, and OAC-2311848), and U.S.~Department of Energy (DOE) Office of Science Advanced Scientific Computing Research program under the ``Uncertainty Quantification for Multifidelity Operator Learning (MOLUcQ)'' project (Project No. 81739), DE-SC0023161, the SciDAC LEADS Institute, and DOE--Fusion Energy Science, under grant number: DE-SC0024583.

\appendix

\end{document}